\documentclass{article}
\usepackage{iclr2027_conference,times}
\usepackage[T1]{fontenc}
\usepackage{amsmath,amssymb,graphicx,booktabs,array}
\usepackage{xcolor,xspace,microtype,enumitem,float}
\usepackage{colortbl}
\usepackage{placeins}
\usepackage{hyperref}
\usepackage{url}
\newcommand{\rw}{R\textsuperscript{2}-WAM\xspace}

\title{\rw : Functional Reuse and Refinement of Historical Adaptations for WAMs}
\author{%
  \bfseries Siting Wang\textsuperscript{1,2,*}, Huawei Ji\textsuperscript{3,*},
  Cheng Deng\textsuperscript{4,\dag}, Minnan Pei\textsuperscript{1,2},
  Xinyu Cui\textsuperscript{1,2}, Lei Ren\textsuperscript{5}\\
  \bfseries Kun Zhan\textsuperscript{5}, Yan Xie\textsuperscript{5},
  Yuhui Wan\textsuperscript{4}, Haifeng Zhang\textsuperscript{1,2},
  Jun Wang\textsuperscript{6}\\[4pt]
  {\normalfont\small
   \begin{tabular}[t]{@{}l@{\qquad}l@{}}
     \multicolumn{2}{@{}l@{}}{\textsuperscript{1} Institute of Automation, Chinese Academy of Sciences, China}\\
     \multicolumn{2}{@{}l@{}}{\textsuperscript{2} University of the Chinese Academy of Sciences, China}\\
     \textsuperscript{3} Shanghai Jiao Tong University, China &
     \textsuperscript{4} University of Edinburgh, UK\\
     \textsuperscript{5} Li Auto Inc., China &
     \textsuperscript{6} University College London, UK\\[2pt]
     \multicolumn{2}{@{}l@{}}{\textsuperscript{*}\,Equal contribution.\qquad
       \textsuperscript{\dag}\,Corresponding author.}
   \end{tabular}}%
}
\hypersetup{%
  hidelinks,
  pdftitle={R2-WAM: Functional Reuse and Refinement of Historical Adaptations for WAMs},
  pdfauthor={Siting Wang, Huawei Ji, Cheng Deng, Minnan Pei, Xinyu Cui, Lei Ren,
    Kun Zhan, Yan Xie, Yuhui Wan, Haifeng Zhang, Jun Wang}%
}
\iclrpreprintcopy
\begin{document}
\maketitle
\begin{abstract}
World-Action Models (WAMs) deployed over long horizons must be repeatedly adapted as tasks and scenes change, yet each adaptation remains tied to its source task. We ask whether saved adapters can serve as reusable experience for new few-shot tasks. Because WAMs route world information, task context, and action generation through separate pathways, a target may benefit from different historical adapters along each pathway, yet still need capabilities absent from the bank. We propose \rw, built on a function-structured adapter with video, context, and action routes. It ranks historical residuals route by route with first-order target-loss scores, learns task-specific compositions, and adds a group-shared new residual with task-specific exposure for missing capabilities. It needs only saved adapters, not historical data. On 35 held-out LIBERO tasks with three demonstrations each, \rw reaches 72.2\% success, exceeding a fresh adapter by 14.3 percentage points (pp), pooled-data initialization by 6.1~pp, and random historical support by 6.5~pp. Alone, the structured adapter outperforms LoRA by 5.2~pp on LIBERO-Object and 14.0~pp on RoboCasa365 with 80 demonstrations. On a real-robot task, \rw gains 50~pp over fresh adaptation with 30 demonstrations.
\end{abstract}
\begingroup
\setlength{\parskip}{3pt}
\section{Introduction}
\label{sec:1}


Robot policies have evolved from vision-language-action (VLA) models \citep{rt2,openvla,pi0} to World-Action Models (WAMs) that jointly model environment dynamics and actions \citep{dreamzero,fast_wam}. As embodied pretraining approaches a million robot trajectories or tens of thousands of GPU-hours \citep{openvla,groot_n1}, stronger priors enable rapid few-shot adaptation and, increasingly, new-task execution from in-context demonstrations without parameter updates \citep{ricl,vivla,zero_wam}, a trend also emphasized in recent industry reports \citep{skild_s1,gen15}.
Deployment on a specific robot, however, still requires parameter updates: new embodiments, scenes, and operational requirements keep arising, and capabilities acquired in context are not retained once the context is gone. Each such update produces an adapter that is typically kept only for its source task. As deployment continues, these adapters accumulate. This raises a natural question: \emph{can saved adapters serve as reusable experience for a new few-shot task?}

We study this question in a long-term deployment setting. 
Such settings are common in practice: a robot on a production line must handle new part variants, and a warehouse robot faces a changing set of items, while the embodiment itself stays largely fixed. 
A robot is first onboarded with easily collected basic-operation demonstrations, which train a shared anchor policy. As related tasks arrive, they are organized into groups that share an operation template, such as placing different objects into the same kind of receptacle. One adapter is trained per group from the same anchor, and the adapters form a historical bank. When a new group of target tasks arrives with a few demonstrations each, the question becomes how to adapt from the anchor while drawing on the bank.


The most direct approach reuses whole historical adapters, as LoRAHub does for language tasks by composing a frozen LoRA bank from a few examples \citep{lorahub}. Whole-adapter reuse, however, assumes that a single historical source serves all parts of the target task. WAMs make this assumption unnecessary. Unlike typical VLAs, where visual and language conditioning are fused into one policy representation, WAMs route world information, task context, and action generation through explicit pathways. A target can therefore draw on different historical adapters along each pathway. On Long-B, for example, the video route draws most on an adapter trained on spatial book-to-shelf placement, whereas the context route draws on one trained on mug-to-plate spatial relations (Figure~\ref{fig:F.1}). Under the same candidate budget, composing adapters route by route outperforms whole-adapter composition by 10.2~pp (Section~\ref{sec:5.4.2}).


Reuse alone is not sufficient either. Language tasks can often be covered by recombining existing modules, but embodied targets introduce new object interactions, spatial relations, and operation sequences that no saved adapter may provide. Continual-learning methods such as CLARE \citep{clare} and DMPEL \citep{dmpel} expand their modules as tasks arrive sequentially, but they make each reuse or expansion decision within a system shaped by earlier tasks. We instead consider a target group that adapts independently from the shared anchor and a frozen bank, and that must both reuse what the bank offers and learn what it lacks.


We propose \textbf{\textit{\rw}}, which combines functional \textbf{R}euse and target-group \textbf{R}efinement. It builds on a function-structured adapter that places trainable modules at the video, context, and action interfaces of a frozen WAM, so that all historical adapters share aligned routes. Functional reuse scores each historical residual route by route by how much it reduces the target action loss to first order, keeps the top candidates, and learns a task-specific composition over them. Target-group refinement then adds one new residual shared by the group and scales it by a learned task-specific exposure, so that new capacity does not disrupt useful historical support. Our main contributions are as follows:


\begin{itemize}[leftmargin=1.2em]
\item We formulate history-aware cross-task few-shot adaptation for WAM deployment and build a LIBERO protocol with onboarding, a 15-adapter historical bank, and held-out target groups.
\item We place a function-structured adapter at a frozen WAM's video, context, and action interfaces; with 80 demonstrations, it beats LoRA by 5.2/14.0~pp on LIBERO-Object/RoboCasa365.
\item We propose \rw, which composes historical residuals route-wise and adds a group-shared residual with task-specific exposure for capabilities absent from the bank. It uses only saved adapters and target demonstrations, allowing historical data to be discarded after adapter training.
\item On 35 held-out LIBERO tasks with three demonstrations each, \rw reaches 72.2\% success: +14.3~pp over a fresh adapter, +6.1~pp over pooled initialization, and +6.5~pp over random support. Real-robot trials with 30 demonstrations yield 5/10 successes versus 0/10 for fresh adaptation.
\end{itemize}

\section{Background}
\label{sec:2}

\subsection{World-Action Models}
\label{sec:2.1}

A World-Action Model jointly predicts a future visual representation and continuous action chunk from observation, instruction, and robot state, typically through interacting video and action pathways. WAMs differ in how future visual information affects action prediction. They may jointly denoise future video and actions with direct cross-modal interaction \citep{dreamzero}, condition inverse dynamics on a predicted future representation \citep{lingbot_va}, or causally block future-to-action flow so actions use only current information. Under causal blocking, future dynamics can be action-conditioned \citep{gigaworld_policy} or modeled in a world pathway parallel to action prediction \citep{fast_wam}. Because actions ignore future visual tokens, video generation can be omitted.

Causal structure also determines how world and action supervision are coupled. WAMs commonly learn generated-variable velocity fields with flow matching, where $\mathcal L_{\mathrm{FM}}=\mathbb E[\|\hat{\mathbf v}-\mathbf v\|_2^2]$. Joint video-action models directly supervise the combined velocity $\mathbf v_{va}=[\mathbf v_v;\mathbf v_a]$. By contrast, separated pathways use a weighted sum of video and action losses.
\begin{equation}
\label{eq:1}
\mathcal L_{\mathrm{WAM}} = \lambda_{\mathrm{video}}\mathcal L_{\mathrm{FM-video}} + \lambda_{\mathrm{action}}\mathcal L_{\mathrm{FM-action}}.
\end{equation}
When future-to-action flow is blocked, action learning is decoupled from future visual targets, leaving video supervision as an independent world-modeling objective. This structure matches our setting: we use the full video-action objective during robot onboarding to establish the base world-action representation, and optimize only the action objective for downstream adaptation.

\subsection{Historical Modular Reuse and Expansion}
\label{sec:2.2}

Parameter-efficient fine-tuning keeps a shared backbone $f_{\theta_0}$ fixed and stores learned modules in a historical bank $\mathcal B$ for reuse beyond their source tasks. Let $D$ denote target data. We distinguish three learning problems by their optimized variables and requirements for retaining prior capabilities.

\textbf{Historical composition.} LoRAHub \citep{lorahub} freezes the backbone and bank, optimizing only historical composition weights $w$: $\min_{w}\mathcal L(D;f_{\theta_0},\mathcal B,w)$.

\textbf{History-aware adaptation.} \rw also freezes the backbone and bank, but jointly optimizes historical compositions $w$ and learnable corrections $\delta$: $\min_{w,\delta}\mathcal L(D;f_{\theta_0},\mathcal B,w,\delta)$. The additional capacity $\delta$ learns capabilities absent from the bank, complementing historical reuse. Section~\ref{sec:4} specifies how these variables are parameterized and optimized.

\textbf{Sequential model evolution.} Continual-learning methods such as DMPEL \citep{dmpel} and CLARE \citep{clare} update a persistent system $\mathcal S_k$ as task data $D_k$ arrive, learning new capabilities while retaining prior ones: $\min_{\mathcal S_k}\mathcal L(D_k;\mathcal S_k)+\lambda\mathcal R_{\mathrm{retain}}(\mathcal S_k,\mathcal S_{k-1})$. The retention term schematically captures capability preservation through regularization, replay, or module freezing. \rw instead studies independent target adaptation from a fixed historical bank.

\section{Problem Setting and Formulation}
\label{sec:3}

\begin{figure}[!t]
\centering
\includegraphics[width=\linewidth,height=.73\textheight,keepaspectratio]{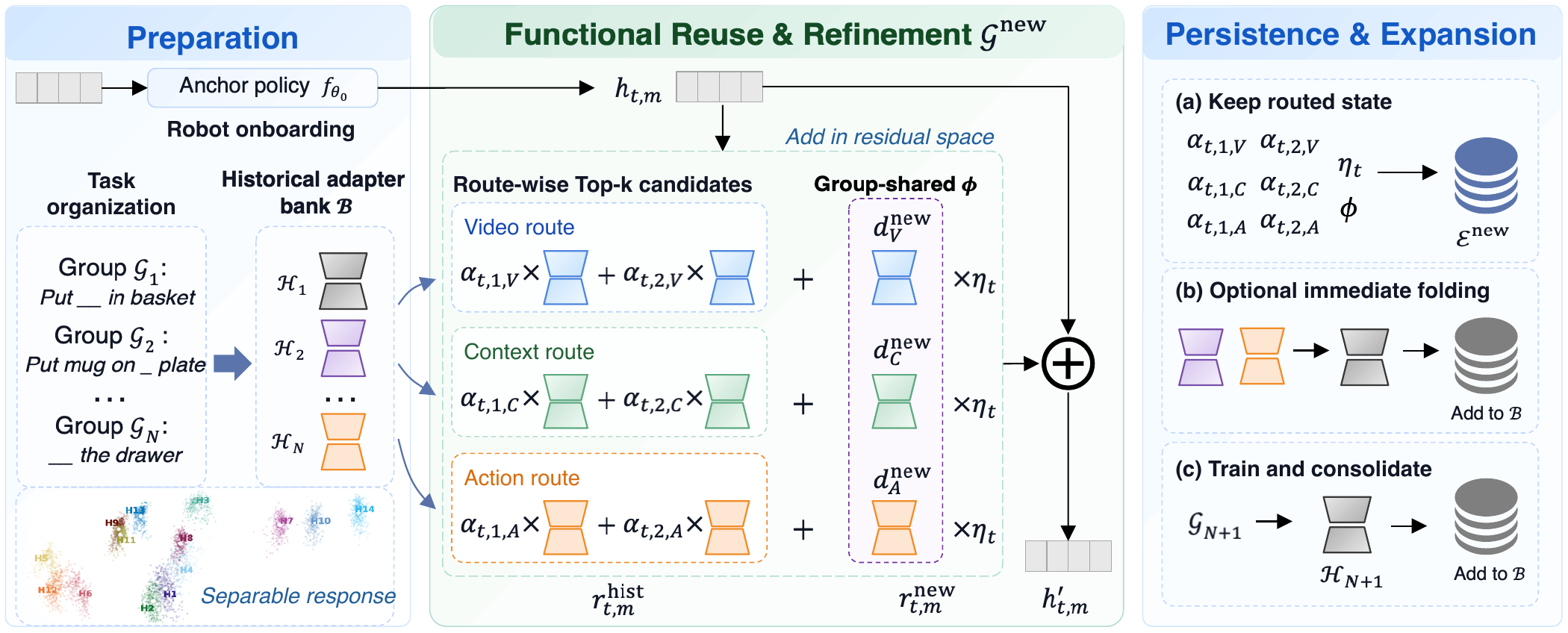}
\vspace{-6pt}
\caption{\textbf{\rw deployment lifecycle.} Task-group adapters build the historical bank from the anchor. For few-shot targets, \rw recombines bank residuals across video, context, and action routes, learns missing capabilities, and supports folding or group-level consolidation.}
\label{fig:1}
\vspace{-8pt}
\end{figure}

We study history-aware cross-task few-shot adaptation with a shared anchor and a frozen historical adapter bank. With both fixed, target groups reuse bank residuals and learn missing capabilities from demonstrations. Section~\ref{sec:6} covers persistence, folding, and bank expansion.

\noindent\textbf{Robot Onboarding and Task Organization.}
When a new model architecture, robot configuration, or deployment scenario prevents direct reuse of an embodied pretrained policy, basic-operation demonstrations train a robot-specific anchor $f_{\theta_0}$. Its video branch inherits a pretrained video generator, and parameter interpolation initializes the action branch. Eq.~\eqref{eq:1} establishes basic action generation and world-action correspondence without needing to cover future tasks. Many embodied manipulation tasks can be viewed as instantiations of a shared operation template, with task-specific entities, spatial arguments, and scenes filling its slots. We therefore organize tasks sharing an operation template into groups $\mathcal G_i=\{\tau_j\}_{j=1}^{M_i}$, with individual tasks differing in their slot instantiations. Stable groups serve as units for accumulating and retaining long-term parameterized experience.

\noindent\textbf{Function-Structured Adaptation Space.}
Each historical group $\mathcal G_i$ learns a single adapter $H_i$ from the shared anchor in a common function-structured space, capturing adaptation shared across its template instantiations. We define $\mathcal R=\{V,C,A\}$ for world information, task context, and action transformation, and write $H_i=\{d^{\mathrm{hist}}_{i,m}\}_{m\in\mathcal R}$. Shared route definitions and interfaces align same-route residuals across adapters for comparison and composition. Historical adapters are trained only with $\mathcal L_{\mathrm{FM\text{-}action}}$ and then frozen into $\mathcal B=\{H_i\}_{i=1}^N$. Appendix~\ref{sec:E} shows stable, separable adapter-specific response signatures, supporting differentiated parameterized experience in this shared space.

\noindent\textbf{History-Aware Target Group Adaptation.}
A target group $\mathcal G^{\mathrm{new}}=\{\tau_t\}_{t=1}^M$ contains tasks sharing an operation template, each with few demonstrations $\mathcal D_t$ and no assumed alignment to a single historical group. Different functions may draw from distinct historical sources, while required capabilities may be absent from the bank. We therefore decompose adaptation for task $t$ and route $m$ as
\begin{equation}
\label{eq:2}
\Delta_{t,m} = r_{t,m}^{\mathrm{hist}} + r_{t,m}^{\mathrm{new}}.
\end{equation}
Functional reuse composes $r_{t,m}^{\mathrm{hist}}$ from bank residuals, while target-group refinement learns $r_{t,m}^{\mathrm{new}}$ for missing capabilities. With $f_{\theta_0}$ and $\mathcal B$ frozen, we optimize the historical composition and new correction on target demonstrations under action supervision, yielding a bank-dependent routed state.

\section{Method}
\label{sec:4}


The function-structured adapter provides aligned video, context, and action interfaces through which functional reuse selects and composes historical capabilities. Because the resulting composition may not fully meet the target's requirements, target-group refinement builds on it by learning complementary corrections while jointly readjusting the historical composition.

Given a target group $\mathcal G^{\mathrm{new}}=\{\tau_t\}_{t=1}^{M}$ with demonstrations $\{\mathcal D_t\}_{t=1}^{M}$, frozen anchor $f_{\theta_0}$, and bank $\mathcal B=\{H_i\}_{i=1}^{N}$, \rw parameterizes the two corrections in Eq.~\eqref{eq:2}. For task $\tau_t$ and route $m\in\mathcal R$,
\begin{equation}
\label{eq:3}
h_{t,m}'
=
h_{t,m}
+
\sum_{i\in S_m}
\alpha_{t,i,m}d_{i,m}^{\mathrm{hist}}(h_{t,m})
+
\eta_t\,d_m^{\mathrm{new}}(h_{t,m};\phi_m)
.
\end{equation}
Here, $h_{t,m}$ is the representation at the current adaptation interface after any upstream adapted computation. Stage 1 selects the route-wise candidate set $S_m$ and learns task-specific historical composition $\alpha_{t,i,m}$. Stage 2 learns the group-shared new residual parameters $\phi_m$ and task-specific exposure $\eta_t$, while jointly readjusting $\alpha_{t,i,m}$. The anchor and historical bank remain frozen throughout.

\begin{figure}[t]
\centering
\includegraphics[width=.7\linewidth,height=.73\textheight,keepaspectratio]{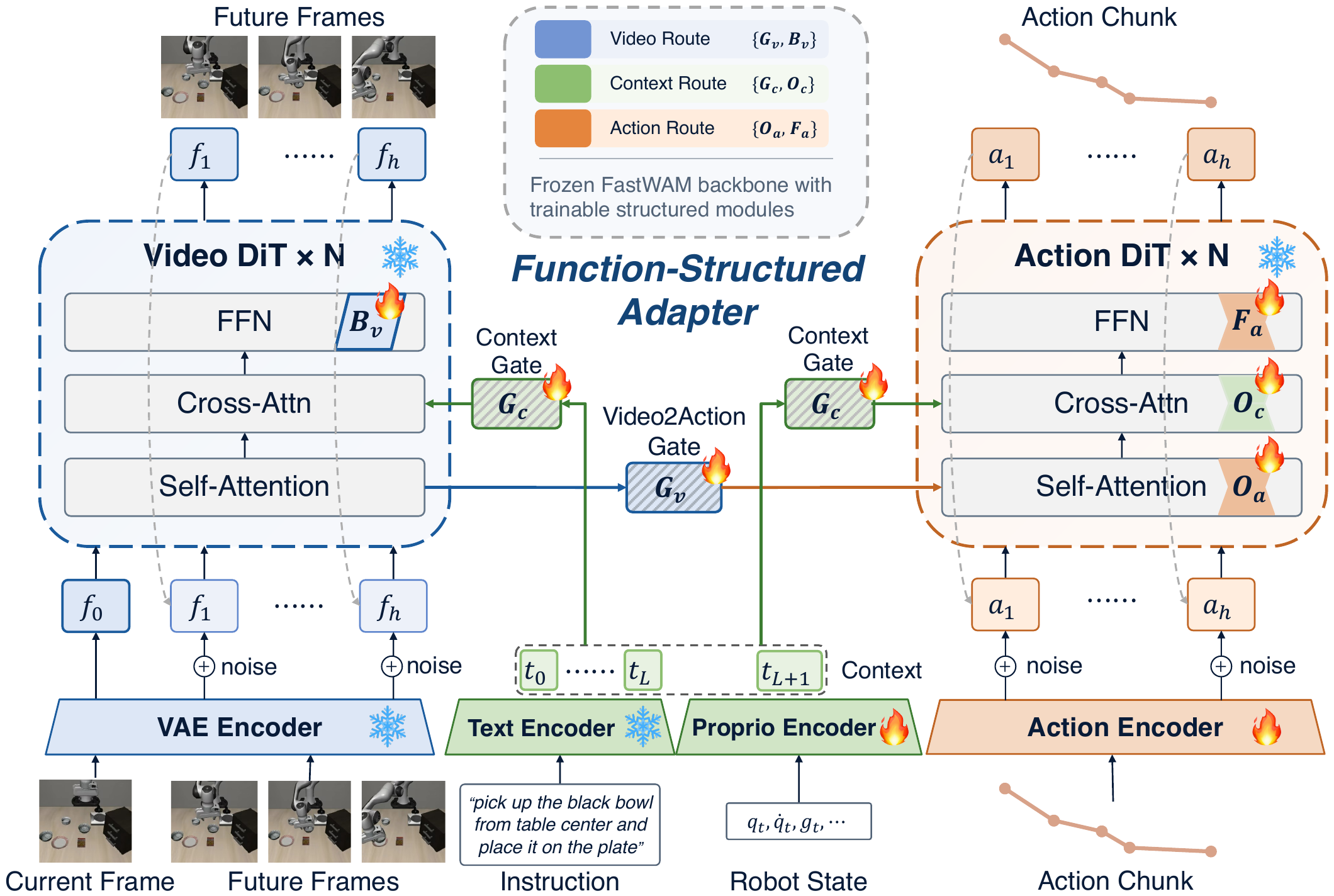}
\vspace{-4pt}
\caption{\textbf{Function-structured adapter in FastWAM.} Six trainable modules on the frozen backbone form video, context, and action routes for world information, task conditioning, and action transformation. Identity or zero-effect initialization preserves the base function and causal mask.}
\label{fig:2}
\vspace{-14pt}
\end{figure}

\subsection{Function-Structured Adapters}
\label{sec:4.1}

To support adaptation from limited demonstrations, we seek an expressive correction space that builds on the frozen backbone's pretrained representations. We place trainable modules at interfaces for visual information, task conditioning, and action transformation, forming video $\{G_v,B_v\}$, context $\{G_c,O_c\}$, and action $\{F_a,O_a\}$ routes (Figure~\ref{fig:2}). Different functions can thus draw on different historical sources, while modules within each route share composition coefficients.

\textbf{Structures matched to functional roles.} Motivated by the expressiveness of input-dependent gated attention \citep{gated_attention}, $G_v$ modulates video values read by action queries, while $G_c$ modulates context values in both branches. Both apply $\widetilde V=g(x)\odot V$, where $g(x)=2\sigma(\ell(x))$ and $\ell$ produces gate logits from input $x$. This introduces nonlinear information modulation while preserving the backbone's causal attention mask. $B_v$ complements visual readout modulation by adding $W_\beta\operatorname{LN}(H_v)$ after the frozen video FFN, allowing the video route to adjust both world features and their contribution to action generation.

Value modulation is complemented by nonlinear adaptation of aggregated representations. $O_c$ adjusts the action-side context readout, while $F_a$ and $O_a$ adapt the action FFN and action self-attention output. Each adds a bottleneck residual $\mathcal A(H)=W_{\mathrm{up}}\operatorname{SiLU}(W_{\mathrm{down}}\operatorname{LN}(H))$ to its input. Thus, the context route couples information modulation with readout adaptation, while the action route provides corrections to action-feature transformations. Gates are initialized at one and additive residuals at zero, preserving the anchor when learning historical adapters and the Stage~1 composition when introducing new residuals.

\textbf{Composition in representation space.} Historical reuse treats learned residuals as corrective functions whose contributions can be adjusted for each target. Shared insertion points allow historical and new residuals to process the same current representation at each interface. Their outputs are then weighted and added as in Eq.~\eqref{eq:3}, retaining each residual's internal transformation and adding the backbone contribution only once. For a fixed input, sigmoid gates and SiLU bottlenecks depend nonlinearly on their parameters. Taking weighted sums of corresponding parameters therefore generally changes the correction functions rather than producing the same weighted sum of residual outputs. Appendix~\ref{sec:B} provides the detailed module parameterizations and initialization.

\subsection{Stage 1: Target-Loss-Driven Functional Reuse}
\label{sec:4.2}

Functional reuse turns frozen bank residuals into target-aligned feature corrections. Target demonstrations first rank them route-wise, then learn task-specific compositions over selected candidates without a semantic retriever or cross-task neural router.

\subsubsection{Route-Wise Historical Transferability}
\label{sec:4.2.1}

We normalize task-dependent action-loss scales by anchor loss before group aggregation.
\begin{equation}
\mathcal L_{\mathrm{FM-action}}^{\mathrm{rel}}
\left(\{\alpha_t\}_{t=1}^{M}\right)
=
\frac{1}{M}\sum_{t=1}^{M}
\frac{
\mathcal L_{\mathrm{FM-action}}(\mathcal D_t;\alpha_t)
}{
\operatorname{stopgrad}
\left[\mathcal L_{\mathrm{FM-action}}(\mathcal D_t;0)\right]
+\epsilon
}.
\end{equation}
Here, $\alpha_t=0$ disables all historical residuals and defines the anchor-relative reference, while the denominator normalizes task scales for both selection and composition. For group-shared probing, we temporarily tie $\alpha_t=\tilde{\alpha}$ across tasks. These probes are distinct from the task-specific composition variables optimized later. The first-order transferability score for adapter $i$ on route $m$ is
\begin{equation}
q_{i,m}
=
-
\left.
\frac{\partial}
{\partial \tilde{\alpha}_{i,m}}
\mathcal L_{\mathrm{FM-action}}^{\mathrm{rel}}
\left(
\{\alpha_t=\tilde{\alpha}\}_{t=1}^{M}
\right)
\right|_{\tilde{\alpha}=0}.
\end{equation}
A small increase $\delta>0$ in only $\tilde{\alpha}_{i,m}$ changes the objective by $-\delta q_{i,m}+O(\delta^2)$, so larger positive $q_{i,m}$ indicates stronger first-order improvement from the shared anchor reference. Route-wise ranking gives the group-shared candidate set $S_m=\operatorname{TopK}_i(q_{i,m},k)$ for composition. The task-specific variant uses untied probes, giving $q_{t,i,m}$ and $S_{t,m}=\operatorname{TopK}_i(q_{t,i,m},k)$ (Section~\ref{sec:5.4.1}).

\subsubsection{Historical Residual Composition}
\label{sec:4.2.2}

The first-order score only proposes candidates. With $S_m$ fixed, target demonstrations optimize task-specific compositions under $\mathcal L_{\mathrm{FM-action}}^{\mathrm{rel}}$. We factor each coefficient into a route strength and a distribution over candidates.
\begin{equation}
\gamma_{t,m}=2\sigma(\rho_{t,m}),\qquad
w_{t,i,m}
=
\frac{\exp(z_{t,i,m})}
{\sum_{j\in S_m}\exp(z_{t,j,m})},
\qquad
\alpha_{t,i,m}
=
\gamma_{t,m}w_{t,i,m}.
\end{equation}
Here, $\gamma_{t,m}$ sets the total historical strength on route $m$, while $w_{t,i,m}$ distributes it across candidates. Thus, $\alpha_{t,i,m}\geq 0$, $\sum_{i\in S_m}\alpha_{t,i,m}=\gamma_{t,m}\in(0,2)$, with support restricted to $S_m$.

During composition, the anchor and historical adapters remain frozen, candidate sets stay fixed, and the new residual is disabled. We optimize $\rho_{t,m}$ and $z_{t,m}=\{z_{t,i,m}\}_{i\in S_m}$ by solving
\begin{equation}
\{\rho_{t,m}^{(0)},z_{t,m}^{(0)}\}
=
\operatorname*{arg\,min}_{\{\rho_{t,m},z_{t,m}\}}
\mathcal L_{\mathrm{FM-action}}^{\mathrm{rel}}
\left(
\{\alpha_t(\rho_t,z_t)\}_{t=1}^{M}
\right).
\end{equation}
From $\gamma_{t,m}=1$ and $w_{t,i,m}=1/k$, optimization yields $\alpha_t^{(0)}$ for the historical correction in Eq.~\eqref{eq:3} and Stage~2 initialization.

\subsection{Stage 2: Target-group refinement}
\label{sec:4.3}

Functional reuse covers only capabilities represented in the bank, so each target group adds one group-shared residual adapter $\phi=\{\phi_m\}_{m\in\mathcal R}$. Zero-effect initialization from Section~\ref{sec:4.1} preserves the Stage~1 composition. Task-specific exposure $\eta_t=\eta_{\mathrm{min}}+(1-\eta_{\mathrm{min}})\sigma(s_t)$ controls this capacity, with fixed lower bound $\eta_{\mathrm{min}}$ and trainable logit $s_t$ shared across all routes of task $t$. A small initial exposure limits disruption, while optimization adapts its strength to each task (Appendix~\ref{sec:A.training}).

Stage~2 replaces the normalized Stage~1 objective with the original action loss and equal task weights, jointly optimizing historical composition, the group-shared new residual, and task-specific exposure,
\begin{equation}
\left(
\{\rho_{t,m}^{*},z_{t,m}^{*}\},
\phi^{*},
\{s_t^{*}\}
\right)
=
\operatorname*{arg\,min}_{\{\rho_{t,m},z_{t,m}\},\phi,\{s_t\}}
\frac{1}{M}\sum_{t=1}^{M}
\mathcal L_{\mathrm{FM-action}}
\left(
\mathcal D_t;\alpha_t,\phi,\eta_t
\right).
\end{equation}
Because Stage~1 learns the historical composition without the new residual, Stage~2 keeps it trainable for joint readjustment. Together, the optimized corrections realize Eq.~\eqref{eq:2}.

\section{Experiments}\label{sec:5}

We evaluate data-budget adaptation in Section~\ref{sec:5.2}, historical reuse and learned compositions in Section~\ref{sec:5.3}, and key design choices in Section~\ref{sec:5.4}, with real-robot validation in Section~\ref{sec:5.5}.

\subsection{Experimental Setup}\label{sec:5.1}

\textbf{Overall protocol.} All experiments use FastWAM~\citep{fast_wam}, matched target data, and closed-loop success. Fresh baselines match Stage~2, while \rw also selects and composes historical support. Appendix~\ref{sec:A} details the protocol.


\textbf{Data-budget evaluation.} A LIBERO Spatial anchor adapts to Object at six budgets spanning 20 to all 454 demonstrations, while a RoboCasa365 anchor trained on pretrain-composite and atomic data adapts to held-out ArrangeBreadBasket with 20 or 80 demonstrations.

\textbf{History-aware evaluation.} Our long-term LIBERO protocol starts from 500 LIBERO-90 onboarding demonstrations spanning 10 manipulation primitives and interaction dynamics. Fifteen groups based on reusable object-target relations, spatial relations, and operation structures yield one bank adapter each. Final evaluation reorganizes 35 Spatial, Object, Goal, and Long tasks, disjoint from onboarding, the bank, and the LIBERO-90 Development Split, into six operation-structured groups with 3 demonstrations and 50 rollouts per subtask.

\subsection{Adaptation across Data Budgets}\label{sec:5.2}

\begin{figure}[t!]
\centering
\setlength{\abovecaptionskip}{4pt}
\includegraphics[width=\linewidth]{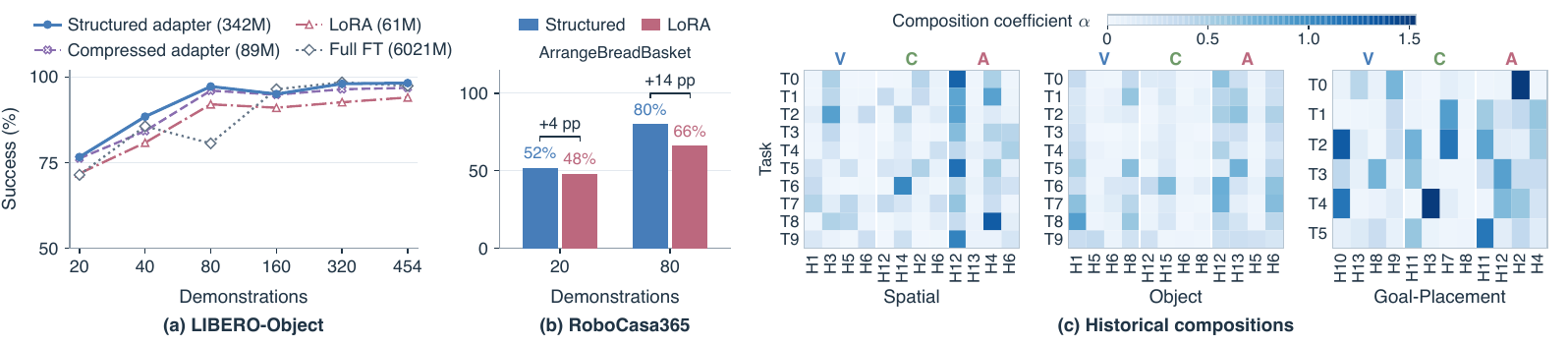}
\caption{\textbf{Data-budget adaptation and historical compositions.} (a) LIBERO-Object methods share a Spatial anchor. (b) RoboCasa365 compares the structured adapter with LoRA. (c) Task-specific Top-4 coefficients for Spatial, Object, and Goal-Placement.}
\label{fig:data-efficiency}\label{fig:composition-main}
\vspace{-12pt}
\label{fig:3}
\end{figure}

\begin{table}[!t]
\caption{\label{tab:history-aware-main}\textbf{Target-group adaptation with historical-experience controls.} Success rates (\%) are shown. Overall is task-weighted over 35 tasks. $\Delta$ is relative to the fresh structured adapter in pp, and the anchor scores 0.0. \textbf{Bold} and underlining mark the top two results.}
\centering
\fontsize{7.5pt}{9pt}\selectfont
\setlength{\tabcolsep}{1.15pt}
\renewcommand{\arraystretch}{1.08}
\newcommand{\gain}[1]{\textcolor{green!45!black}{#1}}
\newcommand{\loss}[1]{\textcolor{red!70!black}{#1}}
\begin{tabular}{@{}lcccccccc@{}}
\toprule
\textbf{Method} & \textbf{Spatial (10)} & \textbf{Object (10)} & \textbf{Goal-Pl. (6)} & \textbf{Long-A (3)} & \textbf{Long-B (4)} & \textbf{Long-C (2)} & \textbf{Overall (35)} & \textbf{$\Delta$ (pp)} \\
\midrule
\multicolumn{9}{@{}l}{\textit{No historical experience}} \\
Full fine-tuning & 63.0 & \underline{83.6} & 80.0 & 35.3 & 24.0 & 10.0 & 61.9 & \gain{+4.0} \\
Fresh LoRA & 58.6 & 72.6 & 59.3 & 22.0 & 27.5 & 13.0 & 53.4 & \loss{$-$4.5} \\
Fresh structured adapter & 68.0 & 72.6 & 75.0 & 18.7 & 26.5 & 5.0 & 57.9 & \multicolumn{1}{c}{ref.} \\
\midrule
\multicolumn{9}{@{}l}{\textit{Pooled historical data}} \\
Pooled-adapter initialization & 65.6 & 72.6 & \textbf{85.0} & 43.3 & \textbf{62.5} & \underline{20.0} & \underline{66.1} & \gain{+8.2} \\
\midrule
\multicolumn{9}{@{}l}{\textit{Modular historical reuse (\rw variants)}} \\
Bank composition only & 3.0 & 0.0 & 0.0 & 0.0 & 0.0 & 0.0 & 0.9 & \loss{$-$57.0} \\
New residual only & 39.6 & 59.0 & 27.7 & 5.3 & 15.0 & 8.0 & 35.5 & \loss{$-$22.4} \\
Scale-matched random bank & 56.5 & 68.0 & \underline{84.2} & 33.3 & 33.8 & 0.0 & 56.7 & $-$1.2 \\
Random candidates (trained bank) & \underline{70.0} & 82.0 & 71.7 & \underline{48.7} & 44.0 & 13.0 & 65.7 & \gain{+7.8} \\
\rowcolor[HTML]{EEF4FF}
\textbf{\rw} (target-loss candidates) & \textbf{78.0} & \textbf{85.6} & 76.7 & \textbf{56.7} & \underline{50.0} & \textbf{30.0} & \textbf{72.2} & \gain{\textbf{+14.3}} \\
\bottomrule
\end{tabular}

\end{table}

Under the Section~\ref{sec:5.1} data-budget protocol, we compare the function-structured adapter with full fine-tuning, tuned LoRA, and a parameter-controlled variant.

\textbf{The structured adapter gains most under limited data.} On LIBERO Spatial-to-Object in Figure~\ref{fig:data-efficiency}(a), it reaches 76.6\% with 20 demonstrations and 97.2\% with 80, versus 71.4\%/80.6\% for full fine-tuning and 71.8\%/92.0\% for LoRA. With more data, full fine-tuning catches up and all methods approach saturation. It therefore improves data efficiency without raising the ceiling.

\textbf{Parameter count does not explain the scaling gap.} LoRA improves through 80 demonstrations but then plateaus around 91.0--94.0\%, whereas the structured adapter reaches 97.2\% at 80. Compressing it from about 342M to 89.3M trainable parameters still yields 76.2\% and 96.0\% at 20 and 80, with the latter exceeding an 81.6M parameter-matched LoRA's 90.0\%. The gap therefore reflects functional parameter organization rather than count (Appendix~\ref{sec:C.2}).

\textbf{RoboCasa365 extends the trend beyond LIBERO.} On unseen composite ArrangeBreadBasket, the structured adapter leads LoRA by 4.0 and 14.0 pp with 20 and 80 demonstrations. The widening advantage on a task combining articulated interaction, pick-and-place, and multistage operations extends the trend beyond LIBERO's Spatial-to-Object split.

Overall, the structured adapter remains data-efficient as target data increase beyond LoRA's plateau.
Appendix~\ref{sec:C.4} shows that the video, context, and action routes provide complementary adaptation degrees of freedom. We next test whether historical adaptations further improve target adaptation.

\subsection{Adaptation with Historical Experience}
\label{sec:5.3}

After establishing standalone adaptation, Table~\ref{tab:history-aware-main} uses matched controls to isolate historical experience, support selection, history organization, and refinement. Full fine-tuning, fresh LoRA, and a fresh structured adapter use no history, while pooled-adapter initialization uses a single adapter trained on pooled historical data. The scale-matched random bank replaces trained historical residuals with frozen, output-scale-matched randomly initialized residuals under the same reuse-and-refinement procedure. Bank composition only removes the new residual, while new residual only removes historical reuse but retains the full method's learnable task-specific exposure, whereas fresh structured adaptation fixes $\eta=1$. Random candidates sample from the trained bank. This baseline and \rw otherwise share the same reuse-and-refinement pipeline and differ only in support selection. We select the Top-4 budget on the LIBERO-90 Development Split before final-target evaluation and report additional variants in Appendix~\ref{sec:D.1}.

\textbf{Historical adapters help, and their selection further matters.}
The anchor scores 0.0\% on every target group, so target competence must be acquired through adaptation. Fresh structured adaptation reaches 57.9\%, while random candidates from the trained bank reach 65.7\%. This gain suggests that reusable capabilities are distributed across the 15 historical adapters, allowing even random subsets to support target adaptation. Target-loss selection from the same trained bank further improves success to 72.2\%, a 6.5 pp gain over random selection, showing the value of support aligned with the target optimization direction. LoRAHub likewise benefits from randomly selected trained LoRAs (34.7\% vs.\ 27.0\% zero-shot; \citealp{lorahub}).

\begin{table}[!t]
\caption{\textbf{Compact Section~\ref{sec:5.4} ablations.} GS and TS denote group-shared and task-specific. Panels summarize personalization, matched-$K$ support construction, and new-residual exposure. Panel (c) reports successes over 10 rollouts per checkpoint.}
\label{tab:ablation-compact}
\label{tab:personalization}
\label{tab:historical-support}
\label{tab:residual-exposure}
\centering
\begin{minipage}[t]{0.330\linewidth}
\vspace{0pt}\centering
{\scriptsize\bfseries (a) Sharing and personalization\par}
\vspace{0.35em}
{\fontsize{7.2}{8.0}\selectfont
\setlength{\tabcolsep}{3.0pt}
\renewcommand{\arraystretch}{1.08}
\begin{tabular}{@{}lcccc@{}}
\toprule
\smash{\raisebox{-6.8pt}{\textbf{Variant}}} & \multicolumn{3}{c}{\textbf{Sharing}} & \smash{\raisebox{-6.8pt}{\textbf{SR}}} \\
\cmidrule(lr){2-4}
 & \textbf{Cand.} & \textbf{$\alpha$} & \textbf{$\eta$} & \\
\midrule
Fully GS & GS & GS & GS & 57.7 \\
+ TS exposure & GS & GS & TS & 58.7 \\
\textbf{+ TS comp. (GSC)} & \textbf{GS} & \textbf{TS} & \textbf{TS} & \textbf{72.2} \\
+ TS candidates & TS & TS & TS & 70.6 \\
\bottomrule
\end{tabular}
}
\end{minipage}\hfill
\begin{minipage}[t]{0.365\linewidth}
\vspace{0pt}\centering
{\scriptsize\bfseries (b) Historical support\par}
\vspace{0.35em}
{\fontsize{7.2}{8.0}\selectfont
\setlength{\tabcolsep}{2.7pt}
\renewcommand{\arraystretch}{1.08}
\begin{tabular}{@{}lccccc@{}}
\toprule
\smash{\raisebox{-6.8pt}{\textbf{Factor}}} & \multicolumn{4}{c}{\textbf{Configuration}} & \smash{\raisebox{-6.8pt}{\textbf{SR}}} \\
\cmidrule(lr){2-5}
 & \textbf{Method} & \textbf{Evidence} & \textbf{Gran.} & \textbf{$K$} & \\
\midrule
Gran. & \textbf{GSC} & loss $q$ & route & 2 & \textbf{54.0} \\
 & WQ & loss $q$ & whole & 2 & 43.8 \\
Rank. & \textbf{WQ} & loss $q$ & whole & 4 & \textbf{46.3} \\
 & TE & task emb. & whole & 4 & 40.0 \\
\bottomrule
\end{tabular}
}
\end{minipage}\hfill
\begin{minipage}[t]{0.295\linewidth}
\vspace{0pt}\centering
{\scriptsize\bfseries (c) New-residual exposure\par}
\vspace{0.35em}
{\fontsize{7.2}{8.0}\selectfont
\setlength{\tabcolsep}{2.7pt}
\renewcommand{\arraystretch}{1.30}
\begin{tabular}{@{}lcccccc@{}}
\toprule
\smash{\raisebox{-6.8pt}{\textbf{Exposure}}} & \multicolumn{3}{c}{\textbf{Task 50}} & \multicolumn{3}{c}{\textbf{Task 9}} \\
\cmidrule(lr){2-4}\cmidrule(lr){5-7}
 & \textbf{S1} & \textbf{e2} & \textbf{e20} & \textbf{S1} & \textbf{e2} & \textbf{e20} \\
\midrule
Direct & 9 & 0 & 9 & 0 & 5 & 9 \\
5-ep ramp & 9 & 8 & 8 & 0 & 4 & \textbf{10} \\
\textbf{Learnable} & 9 & 8 & \textbf{10} & 0 & \textbf{9} & \textbf{10} \\
\bottomrule
\end{tabular}
}
\end{minipage}

\end{table}

To test the contribution of learned historical capabilities, we replace the trained bank with frozen, output-scale-matched random residuals \citep{lora_recycling} under the same reuse-and-refinement procedure. Success decreases from 72.2\% to 56.7\%. The trained bank performs better in five of six groups, with Goal-Placement as the exception. This exception may reflect the group's heterogeneous adaptation requirements: the same bank achieves higher success with task-specific Top-2 selection or full residual exposure (Appendices~\ref{sec:D.1} and~\ref{sec:D.5}), which respectively provide more personalized historical support and greater exposure to newly learned corrections.

\textbf{Pooled and modular history organize experience differently.}
Pooled-adapter initialization reaches 66.1\%, close to modular reuse with random candidates at 65.7\%, but their gains differ across groups. Modular reuse is stronger on Spatial, Object, and Long-A, while pooled initialization performs better on Goal-Placement and Long-B. Joint historical training may establish cross-task interactions, whereas modular storage preserves separable experience for recombination.

\textbf{Historical reuse and new refinement are complementary.}
Bank composition only reaches 0.9\% even under the full target optimization budget, while new residual only reaches 35.5\%. Their combination reaches 72.2\%, substantially exceeding either component alone. Historical composition therefore provides useful support but does not by itself meet the target's adaptation requirements. On Object, fixing $\eta=1$ improves no-history adaptation but reduces success with history (Appendix~\ref{sec:D.5}). New-residual-only thus measures history removal under the full method's exposure setting, whereas fresh adaptation is the standalone baseline.

\textbf{Learned compositions further reflect target-group heterogeneity.}
Figure~\ref{fig:3}(c) shows coefficient dispersion increasing from Object to Spatial to Goal-Placement, with mean coefficient distances of 0.711, 1.044, and 1.874. Consistent groups share stable patterns, while heterogeneous tasks weight common candidates differently. These parameter patterns echo the group-wise performance differences and motivate Section~\ref{sec:6}'s persistence and consolidation analysis.

\FloatBarrier
\subsection{Ablations on Reuse and Refinement}\label{sec:5.4}

Three ablations test where task-specific freedom is needed, how granularity and ranking evidence shape historical support, and how exposure controls new-residual refinement.

\subsubsection{Sharing and Personalization}\label{sec:5.4.1}

We progressively personalize new-residual exposure, historical composition, and candidate selection from a fully group-shared variant.

\textbf{Task-specific composition captures most within-group variation.}
Starting fully GS at 57.7\%, personalizing exposure, composition, and candidates successively yields 58.7\%, 72.2\%, and 70.6\%. The small exposure and large composition gains show that groups can share candidates while tasks need distinct capability combinations. Candidate personalization gives no overall gain but helps heterogeneous groups (Appendix~\ref{sec:D.1}). We therefore use shared candidates with task-specific composition to preserve task-level reuse flexibility within a shared candidate space.

\begin{figure}[!t]
\centering
\setlength{\abovecaptionskip}{4pt}
\includegraphics[width=\linewidth]{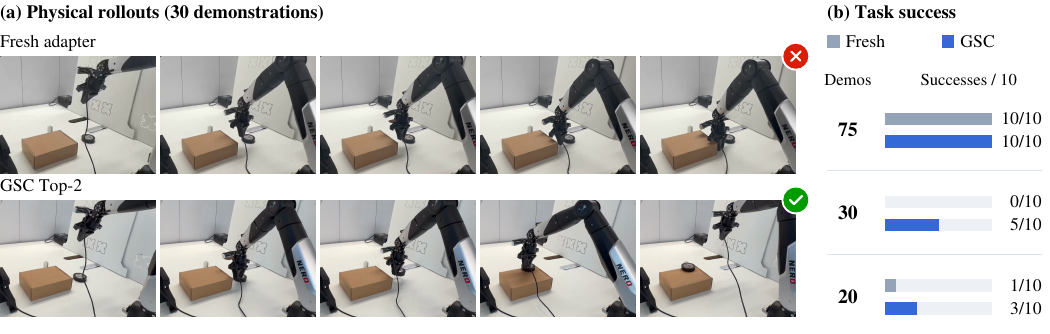}
\caption{\textbf{Real-robot adaptation on tape-on-box.} (a) Selected frames from 30-demonstration trials: Fresh fails, whereas GSC Top-2 succeeds. (b) Successes in 10 evaluation trials per budget. GSC uses three demonstrations for ranking and initial composition fitting.}
\label{fig:real-robot}
\end{figure}

\subsubsection{Historical Support Construction}\label{sec:5.4.2}

We compare historical-support construction on Long-B under matched-$K$ settings, using whole-adapter $q$ ranking (WQ) and task-embedding retrieval (TE) as baselines.

\textbf{Route-wise composition better captures functional combinations across histories.}
With target-loss evidence and Top-2 fixed, route-wise GSC reaches 54.0\% versus WQ at 43.8\%, a 10.2 pp gain. A target's reusable capabilities need not align with one historical adapter because its routes can draw from different histories.

\textbf{Target-loss evidence better identifies support for optimization than task semantics.}
At fixed whole-adapter Top-4, target-loss WQ reaches 46.3\% versus TE at 40.0\%, isolating ranking evidence. TE selects H7, H8, H10, and H15, which respectively match Long-B's drawer, fixture-state change, stove, and cabinet manipulations and form a reasonable semantic prior. WQ selects H6, H8, H11, and H12, with less direct matches but higher success. Thus, semantics and parameter transferability differ, while $q$ better identifies optimization support (Appendix~\ref{sec:D.2}).

\subsubsection{New-Residual Exposure}\label{sec:5.4.3}

We compare three ways of scaling the new residual during refinement on two held-out LIBERO-90 Development Split tasks with different routed states after Stage~1 (Table~\ref{tab:residual-exposure}(c)). \textbf{Direct} uses full exposure throughout ($\eta_t=1$). \textbf{Fixed-ramp} linearly increases exposure from 0 to 1 over the first five refinement epochs and then holds it at 1. \textbf{Learnable} initializes $\eta_t$ at 0.1 and optimizes it using the target training loss (Section~\ref{sec:4.3}).

\textbf{Task-specific learnable exposure adapts refinement to historical coverage.}
Task~50 is an H1-related Basket Family Expansion case where historical reuse already reaches 9/10, while Task~9 provides a contrasting 0/10 Stage~1 state. Direct exposure drives Task~50 to 0/10 early and disrupts established support, whereas a fixed ramp limits disruption but learns slowly on Task~9. Learnable exposure preserves Task~50 and reaches 10/10, while raising Task~9 to 9/10 by refinement epoch~2. Thus, $\eta_t$ adapts new-residual strength to historical support and balances reuse with refinement.

Together, the ablations assign distinct roles to sharing, reuse, and refinement. Groups share candidates, task-specific composition handles within-group variation, target-loss evidence builds route-wise support, and task-specific exposure scales new capacity to historical coverage.

\subsection{Real-Robot Experiments}\label{sec:5.5}

We test historical reuse on NERO with an anchor trained on DROID~\citep{droid} using DreamZero preprocessing~\citep{dreamzero}. Four adapters, each trained on 75 demonstrations, form a frozen bank. For \textit{placing tape on a box}, fresh structured adaptation and GSC Top-2 use 75, 30, or 20 training demonstrations and 10 physical trials per condition for evaluation (Appendix~\ref{sec:A.2}).

\textbf{Historical reuse helps under limited target data.} As shown in Figure~\ref{fig:real-robot}, both methods solve every trial with 75 demonstrations, whereas GSC retains higher success at 30 and 20. The selected tape-in-box and remote-control-on-box adapters share the target's object or placement structure (Appendix~\ref{sec:real-robot-support}). Qualitatively, low-data fresh adaptation often repeatedly descends without completing the grasp-and-place sequence. GSC more consistently follows the intended trajectory, with remaining failures involving imprecise grasps. Historical reuse may thus support coarse motion structure, while grasp precision remains limiting.

\newpage
\setlength{\parskip}{6pt plus 5pt minus 1pt}
\section{Discussion: Experience Persistence and Bank Expansion}\label{sec:6}
\vspace{-4pt}

\rw separates current adaptation from historical bank expansion. It retains a bank-dependent routed state before consolidating accumulated experience into the bank.

\vspace{-3pt}
\textbf{Short-term persistence retains the routed state or folds it into standalone parameters.}
After adaptation, $\mathcal E^{\mathrm{new}}=\{\phi^{*},S^{*},\{\boldsymbol{\alpha}_t^{*},\eta_t^{*}\}_{t=1}^{M}\}$ still depends on the selected historical adapters and is not a standalone bank entry. For one task, $(\boldsymbol{\alpha}^{*},\eta^{*})$ weights historical and new residuals that read the same input at each functional interface and add in parallel. Their sum therefore reparameterizes exactly as a standalone residual adapter. A target group instead has $M$ task-specific pairs $(\boldsymbol{\alpha}_t^{*},\eta_t^{*})$ that must be compressed into $\bar{\boldsymbol{\alpha}}$ and $\bar{\eta}$ before the same folding. Only this task-specific-to-shared compression introduces approximation, so group-level folding is most suitable when compositions are consistent across tasks (Section~\ref{sec:5.3}). Appendix~\ref{sec:F.1}--\ref{sec:F.2} derives both cases.

\textbf{Long-term consolidation turns accumulated experience into a new historical adapter.}
When target experience cannot form a unified group-level folded adapter, we continue accumulating related tasks and demonstrations. Once they form a stable shared operation structure, we reorganize them as $\mathcal G_{N+1}$, train a standalone function-structured adapter $H_{N+1}$ from the shared anchor, and update $\mathcal B\leftarrow\mathcal B\cup\{H_{N+1}\}$. Future targets recompute transferability without router retraining. Nonmonotonic bank-size effects motivate grouping by transfer and refinement requirements (Appendix~\ref{sec:bank-size}).

\textbf{Parameterized experience simplifies bank maintenance.}
Pooled-adapter initialization requires revisiting historical demonstrations, whereas \rw reuses frozen adapters without the original trajectories, reducing dependence on long-term raw-data retention. Operation templates already specified during task design directly define bank groups without an additional grouping step.

\vspace{-8pt}
\section{Related Works}
\label{sec:7}
\vspace{-5pt}



\textbf{Robot policy adaptation.}
Existing methods improve new-task adaptation by constraining trainable parameters through LoRA, structured conditioning, or selective updates \citep{lora,openvla,controlvla,robotic_steering}, or by optimizing low-dimensional primitive compositions, action heads, or latent prompts \citep{palo,mos_vla,ttt_vla}. Others adapt lightweight parameters or memory from test-time demonstrations \citep{wam_ttt,robotttt}, or infer new-task behavior directly from demonstration context \citep{ricl,vivla,zero_wam}. These approaches primarily reduce adaptation cost from a shared policy prior. \rw instead asks whether parameters learned and saved during earlier adaptations can become priors for later tasks.

\vspace{-3pt}
\textbf{Historical parameter reuse.}
Historical adapters can be retrieved through task semantics or representations \citep{ramole,lorauter,moira}. In continual learning, DMPEL combines historical experts through a learned router as the library expands \citep{dmpel}, while CLARE uses representation novelty to choose between reuse and expansion \citep{clare}. Closer to our setting, LoRAHub adapts an unseen target by composing frozen modules from a few examples \citep{lorahub}. \rw studies target-given reuse for embodied WAMs. Target supervision builds task-specific compositions whose video, context, and action routes draw from different historical sources, while a group-shared residual learns missing capabilities.

\vspace{-9pt}
\section{Conclusion}
\vspace{-6pt}

We introduce \rw for history-aware cross-task few-shot WAM adaptation and turn saved adaptations into reusable parameterized experience. It recombines historical residuals across video, context, and action routes and refines capabilities absent from the bank. Experiments show its function-structured space is highly data-efficient and accumulated adaptations outperform fresh adaptation. They therefore form a reusable experience base for future tasks and long-term WAM deployment.

\par
\pagebreak
\endgroup

\subsection*{AI use statement}
OpenAI Codex assisted with language, presentation, organization, literature search, \LaTeX{} formatting, and revisions to result descriptions and interpretations, but did not generate experimental data.

\subsection*{Reproducibility statement}
Sections~\ref{sec:3} and~\ref{sec:4.1}--\ref{sec:4.3} specify the problem formulation, function-structured adapter, target-loss-driven historical selection and composition, and target-group refinement objectives. Section~\ref{sec:5.1} describes the data-budget and history-aware evaluation protocols. Appendix~\ref{sec:A} provides the benchmark construction, task splits, shared backbone initialization, training and evaluation settings, deterministic sampling procedure, and hyperparameters. Appendix~\ref{sec:B} details the adapter parameterizations and initialization. Appendices~\ref{sec:C}--\ref{sec:E} report baseline selection, parameter-controlled comparisons, complete results, ablations, candidate rankings, sampling stability, system profiling, and historical-adapter analyses. Appendix~\ref{sec:F} gives the derivations and protocols for experience persistence and bank expansion.

\clearpage
\appendix
\makeatletter
\setlength{\@fptop}{0pt}
\setlength{\@fpsep}{12pt plus 2pt minus 2pt}
\setlength{\@fpbot}{0pt plus 1fil}
\makeatother
\section{Experimental Protocols}
\label{sec:A}

We detail the benchmark, data splits, training, and evaluation protocols for Section~\ref{sec:5.1} and the real-robot experiments in Section~\ref{sec:5.5}.

\subsection{Simulation Protocol}
\label{sec:A.1}

\subsubsection{Benchmark Construction and Task Splits}
\label{sec:A.benchmark}

\paragraph{Robot onboarding.}

The anchor policy uses 500 demonstrations balanced across the 10 manipulation families below. This split covers varied manipulation primitives and interaction dynamics without extending the anchor to extensive object-specific semantics or multi-stage compositions.

\begin{table}[!t]
\caption{\textbf{Robot onboarding data.} The 500 demonstrations evenly cover 10 manipulation families. We list task IDs, demonstration counts, and covered primitives or interactions.}
\label{tab:A.1}
\centering
\normalsize
\setlength{\tabcolsep}{5pt}
\renewcommand{\arraystretch}{1.16}
\begin{tabular}{@{}llcl@{}}
\toprule
\textbf{Capability family} & \textbf{IDs} & \textbf{Demos} & \textbf{Covered primitive / interaction} \\
\midrule
Drawer open / close & 7, 11, 0, 28 & 50 & prismatic pull / push \\
Microwave open / close & 35, 33 & 50 & revolute articulation \\
Stove on / off & 20, 44, 39 & 50 & rotary / state actuation \\
Bowl \(\rightarrow\) drawer & 2, 29 & 50 & articulated place-in \\
Soup \(\rightarrow\) tray & 55 & 50 & generic place-in \\
Pan \(\rightarrow\) stove & 18 & 50 & large-object place-on \\
Mug \(\rightarrow\) plate & 71 & 50 & small-object place-on \\
Bowl \(\rightarrow\) bowl & 17 & 50 & stacking / precision contact \\
Bowl \(\rightarrow\) right of plate & 37 & 50 & relative free-space placement \\
Pan \(\rightarrow\) under shelf & 42 & 50 & constrained placement \\
\bottomrule
\end{tabular}

\end{table}
\FloatBarrier

\paragraph{Historical adapter bank.}

The historical bank is organized into 15 task groups by reusable object--target relations, spatial relations, and operation structures, rather than original LIBERO suite boundaries. Each group corresponds to an independently trained and frozen function-structured adapter.

\begin{table}[!t]
\caption{\textbf{Complete historical adapter bank task split.} Each of H1--H15 corresponds to one task group. We list capability families, LIBERO-90 task IDs, and primary reusable operation structures.}
\label{tab:A.2}
\centering
\small
\setlength{\tabcolsep}{2.8pt}
\renewcommand{\arraystretch}{1.04}
\begin{tabular}{@{}clll@{}}
\toprule
\textbf{Adapter} & \textbf{Capability family} & \textbf{IDs} & \textbf{Main reusable structure} \\
\midrule
H1 & Food \(\rightarrow\) Basket & 46, 48, 52, 53 & same receptacle across food instances \\
H2 & Food \(\rightarrow\) Tray & 56, 57, 58, 59 & tray receptacle placement \\
H3 & Spatial Bowl \(\rightarrow\) Plate & 12, 13, 14 & source-side spatial disambiguation \\
H4 & Relative Free-space Placement & 34, 69, 70 & reference-relative target region \\
H5 & Book \(\rightarrow\) Caddy Compartments & 73, 74, 75, 78, 79, 80 & compartment-specific placement \\
H6 & Spatial Book \(\rightarrow\) Shelf & 86, 87, 88, 89 & source disambiguation + shelf geometry \\
H7 & Drawer Place + Close & 3, 4, 5 & placement + fixture-state composition \\
H8 & Object \(\rightarrow\) Drawer & 24, 26, 32 & atomic drawer placement \\
H9 & Moka \(\rightarrow\) Stove & 19, 38 & atomic moka/stove placement \\
H10 & Stove--Pan Composition & 21, 45 & stove/pan multi-step structure \\
H11 & Pan Support Placement & 40, 41 & pan support geometry \\
H12 & Mug \(\rightarrow\) Spatial Plate & 65, 66, 67, 68, 72 & mug/plate spatial relations \\
H13 & Object \(\rightarrow\) Right of Caddy & 76, 84, 85 & caddy-relative placement \\
H14 & Stack / Stack-and-Place & 16, 63, 64 & stacking and compositional placement \\
H15 & Bowl \(\rightarrow\) Cabinet Top & 10, 15, 25, 31, 43 & cabinet-top placement \\
\bottomrule
\end{tabular}

\end{table}

\newpage
\paragraph{Development split.}

The LIBERO-90 Development Split is disjoint from the anchor and historical bank and is reserved for method development and hyperparameter selection.

\begin{table}[!t]
\caption{\textbf{Development Split.} Five LIBERO-90 task families support method development and hyperparameter selection and are separated from the anchor, historical bank, and final target evaluation.}
\label{tab:A.3}
\centering
\small
\setlength{\tabcolsep}{3.2pt}
\renewcommand{\arraystretch}{1.08}
\begin{tabular}{@{}lll@{}}
\toprule
\textbf{Dev family} & \textbf{IDs} & \textbf{Relation to historical bank} \\
\midrule
D1 Basket Family Expansion & 47, 49, 50, 51, 54 & H1-related held-out objects / scenes \\
D2 Tray Family Expansion & 60, 61, 62 & H2-related placement with object/spatial variation \\
D3 Caddy New-Scene Transfer & 81, 82, 83 & H5-related new-scene transfer \\
D4 Drawer / Fixture Workflow & 1, 6, 22, 23 & articulation and fixture-state composition \\
D5 Bowl \(\rightarrow\) Plate Transfer & 9, 30, 36 & H3-related bowl-to-plate transfer \\
\bottomrule
\end{tabular}

\end{table}

\paragraph{Target-group reorganization.}

LIBERO-Spatial and LIBERO-Object retain their original suite organization because their tasks share consistent structures, whereas the more heterogeneous Goal and Long-Horizon suites are reorganized by shared operations. We define Goal-Placement as a controlled set with the common single-step \textit{put A on B} structure; Goal-3, \textit{open the top drawer and put the bowl inside}, instead joins Long-B because its composite manipulation and fixture-state transition match that group. We exclude the five tasks in Table~\ref{tab:A.4-excluded}: Goal-0, Goal-5, and Goal-7 introduce fixture opening, planar pushing, or fixture activation rather than the intended placement structure, while Long-5 and Long-8 do not align cleanly with the shared operational skeletons of Long-A/B/C. These exclusions keep groups comparable and stop structurally distinct tasks from dominating.

\begin{table}[!t]
\caption{\textbf{Tasks excluded from the reorganized target groups.} Goal exclusions preserve the common \textit{put A on B} form, and Long exclusions avoid singleton operation structures.}
\label{tab:A.4-excluded}
\centering
\fontsize{7.5}{8.6}\selectfont
\setlength{\tabcolsep}{3pt}
\renewcommand{\arraystretch}{1.10}
\begin{tabular}{@{}lll@{}}
\toprule
\textbf{Task} & \textbf{Instruction} & \textbf{Exclusion reason} \\
\midrule
Goal-0 & \textit{open the middle drawer of the cabinet} & Not \textit{put A on B}: fixture opening. \\
Goal-5 & \textit{push the plate to the front of the stove} & Not \textit{put A on B}: planar pushing. \\
Goal-7 & \textit{turn on the stove} & Not \textit{put A on B}: fixture activation. \\
Long-5 & \textit{pick up the book and place it in the back compartment of the caddy} & Atomic; no shared Long structure. \\
Long-8 & \textit{put both moka pots on the stove} & Different dynamics from Long-A/B/C. \\
\bottomrule
\end{tabular}
\normalsize
\setlength{\tabcolsep}{4pt}
\renewcommand{\arraystretch}{1}

\end{table}

\begin{table}[!t]
\caption{\textbf{Group-level reorganization of held-out targets.} Groups follow source and shared operation structure; Goal and Long-A denote Goal-Placement and Long-A-core.}
\label{tab:A.4}
\centering
\small
\setlength{\tabcolsep}{4pt}
\renewcommand{\arraystretch}{1.08}
\begin{tabular}{@{}lll@{}}
\toprule
\textbf{Target group} & \textbf{Included tasks} & \textbf{Shared structure} \\
\midrule
Spatial & original LIBERO-Spatial tasks & spatially conditioned bowl-to-plate manipulation \\
Object & original LIBERO-Object tasks & object-conditioned basket placement \\
Goal & Goal-1, 2, 4, 6, 8, 9 & single-goal object / receptacle manipulation \\
Long-A & Long-0, 1, 7 & two objects \(\rightarrow\) same target (basket) \\
Long-B & Long-2, 3, 9 + Goal-3 & manipulation + fixture state change \\
Long-C & Long-4, 6 & two distinct subgoals with spatial / target relations \\
\bottomrule
\end{tabular}

\end{table}
\FloatBarrier

\paragraph{Leakage control.}

We omit LIBERO-90 near-duplicates of evaluation tasks.

\vspace{-6pt}
\begin{table}[!t]
\caption{\textbf{LIBERO-90 tasks excluded to prevent leakage.} Their semantics or operation structures duplicate evaluation tasks, so they are omitted from the anchor, bank, and Development Split.}
\label{tab:A.5}
\centering
\small
\setlength{\tabcolsep}{2.8pt}
\renewcommand{\arraystretch}{1.08}
\begin{tabular}{@{}cll@{}}
\toprule
\textbf{ID} & \textbf{Instruction} & \textbf{Exclusion reason} \\
\midrule
8 & \textit{open the top drawer of the cabinet and put the bowl in it} & nearly equivalent to Goal-3 \\
27 & \textit{put the wine bottle on the wine rack} & nearly equivalent to Goal-9 \\
77 & \textit{pick up the book and place it in the back compartment of the caddy} & identical / near-identical to Long-5 \\
\bottomrule
\end{tabular}

\end{table}
\FloatBarrier

\newpage
\subsubsection{Training and Evaluation Details}
\label{sec:A.training}

This section describes the shared FastWAM implementation, data-budget evaluation, history-aware main evaluation, and Development Split ablations used only for mechanism analysis.

\begin{table}[!t]
\caption{\textbf{Shared FastWAM backbone initialization for both evaluation protocols.}}
\label{tab:A.6}
\centering
\normalsize
\setlength{\tabcolsep}{5pt}
\renewcommand{\arraystretch}{1.18}
\begin{tabular}{@{}ll@{}}
\toprule
\textbf{Component} & \textbf{Setting} \\
\midrule
video DiT & initialized from Wan2.2-TI2V-5B \\
Text encoder & Wan2.1-T2V-1.3B text encoder \\
action DiT & initialized by interpolation from the video DiT \\
Main-experiment seeds & 42, 43, 44 \\
\bottomrule
\end{tabular}

\end{table}
\FloatBarrier

\paragraph{Data-budget evaluation protocol.}

We report the data budgets, optimization, checkpoints, and closed-loop evaluation used for the LIBERO-Object and RoboCasa365 experiments in Section~\ref{sec:5.2}.

\begin{table}[!t]
\caption{\textbf{Data-budget training and evaluation settings.} LR and BS denote learning rate and global batch size, and L/RC denotes LIBERO/RoboCasa365. LIBERO uses 20/40/80/160/320/454 demonstrations with BS 64 through 80 and 128 above 80. RoboCasa365 uses 20/80 demonstrations and BS 256. All methods train for 10 epochs. LoRA and adapter LRs are 20-demo references scaled by optimizer-step count at other budgets. Each subtask uses 50 rollouts.}
\label{tab:A.7}
\centering
\small
\setlength{\tabcolsep}{2.4pt}
\renewcommand{\arraystretch}{1.18}
\begin{tabular}{@{}lccccc@{}}
\toprule
\textbf{Method} & \textbf{Budget} & \textbf{LR / schedule} & \textbf{BS (L / RC)} & \textbf{Loss} & \textbf{Checkpoint} \\
\midrule
Anchor training & 10 epochs & $1\times10^{-4}$ & 128 / 512 & video + action & final \\
Full FT & 10 epochs & $1\times10^{-4}$, fixed & 64/128 / 256 & action & best loss \\
LoRA & 10 epochs & ref. $3\times10^{-3}$ & 64/128 / 256 & action & best loss \\
Structured adapter & 10 epochs & ref. $1\times10^{-3}$ & 64/128 / 256 & action & best loss \\
\bottomrule
\end{tabular}

\end{table}
\FloatBarrier

\paragraph{History-aware evaluation protocol.}

We give the history-aware protocol for Sections~\ref{sec:5.3}--\ref{sec:5.4}, covering bank preparation, $q$-based ranking, both adaptation stages, and closed-loop evaluation.

\begin{table}[!t]
\caption{\textbf{History-aware training and evaluation settings.} LR/BS mean learning rate/global batch size. Bank LRs are group-specific. The three fresh baselines and Stage 2 share valid fit3 windows. Stage 2 uses cosine-decayed LRs of $10^{-3}$, $10^{-4}$, and $10^{-2}$ for $\phi$ plus input encoders, $\alpha$, and $\eta$.}
\label{tab:A.8}
\centering
\small
\setlength{\tabcolsep}{3.2pt}
\renewcommand{\arraystretch}{1.18}
\begin{tabular}{@{}lllccc@{}}
\toprule
\textbf{Stage / item} & \textbf{Training data} & \textbf{Budget} & \textbf{LR / schedule} & \textbf{BS} & \textbf{Loss} \\
\midrule
Anchor & 500 onboarding demos (\ref{sec:A.1}) & 10 epochs & $1\times10^{-4}$ & 128 & video + action \\
Bank H1--H15 & groups (\ref{sec:A.1}) & 10 epochs & $(2.5$--$3.5)\!\times\!10^{-4}$ & 64 & action \\
Full FT & all valid fit3 windows & 20 epochs & $1\times10^{-4}$ & 64 & action \\
Fresh LoRA & all valid fit3 windows & 20 epochs & $1\times10^{-3}$ & 64 & action \\
Fresh structured adapter & all valid fit3 windows & 20 epochs & $1\times10^{-3}$ & 64 & action \\
Stage 0: $q$ & 24 windows $\times$ 3 NoisePacks & --- & --- & --- & action \\
Stage 1: reuse & same 72 instances as $q$ & 108 steps & 0.05, fixed & 64 & action \\
Stage 2: refinement & all valid fit3 windows & 20 epochs & cosine decay & 64 & action \\
\bottomrule
\end{tabular}

\end{table}
\FloatBarrier

\textbf{Exposure bounds and initialization.} Stage~2 sets $\eta_{\mathrm{min}}=0.05$ and initializes $\eta_t^{(0)}=0.1$ through $s_t^{(0)}=\log[(0.1-0.05)/(1-0.1)]\approx-2.8904$, giving $0.05<\eta_t<1$.

\textbf{Deterministic $q$ support.} We divide each target trajectory into 8 approximately equal temporal bins and use seeded-uniform sampling to fix one window per bin. Thus each task's $q$ support contains
\begin{equation}
3\ \text{trajectories}
\times 8\ \text{bins}
\times 3\ \text{NoisePacks}
=72\ \text{window--NoisePack instances}
\quad (24\ \text{unique windows}).
\end{equation}
Each sampled window uses 3 fixed, paired NoisePacks. The $q$ computation and Stage 1 reuse the same windows, noise, and timesteps, while Stage 2 uses all valid fit3 windows. Appendix~\ref{sec:q_sampling_stability} tests sensitivity to NoisePack and temporal-window sampling.

\subsection{Real-Robot Protocol}
\label{sec:A.2}

\textbf{Anchor and robot.} We conduct experiments on NERO using head, top, and wrist RGB observations. The shared FastWAM anchor is trained on 57,732 DROID trajectories \citep{droid} from DreamZero's preprocessed dataset \citep{dreamzero}, which retains successful, language-annotated episodes and removes idle frames. We train the anchor for 50,000 steps with global batch size 512 and freeze it during subsequent adaptation.

\begin{figure}[p]
\centering
\includegraphics[width=\linewidth,height=.88\textheight,keepaspectratio]{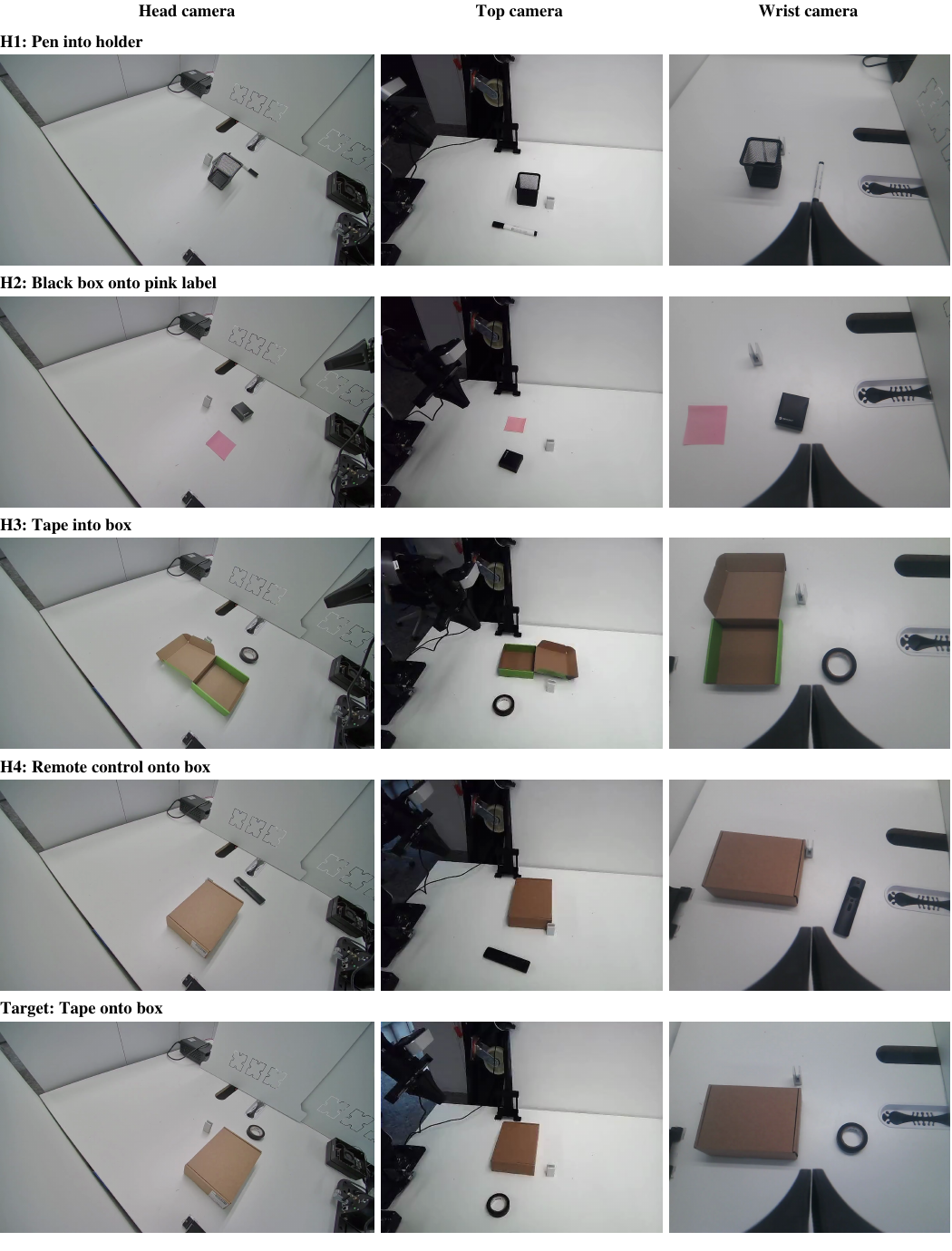}
\caption{\textbf{Real-robot task layouts.} H1--H4 are the historical tasks, and tape-on-box is the target. Each row shows synchronized head, top, and wrist views near the start of one demonstration.}
\label{fig:real-task-layouts}
\end{figure}

\textbf{Tasks and data.} Figure~\ref{fig:real-task-layouts} shows the four historical tasks and the held-out target, \textit{placing tape on a box}. Each historical task provides 75 demonstrations for independently training an adapter, yielding a frozen bank of four adapters. We compare fresh structured adaptation and GSC Top-2 using identical, nested target training sets of 20, 30, and 75 demonstrations. Three additional demonstrations are reserved for offline validation and excluded from optimization.

\textbf{Adaptation and evaluation.} GSC Top-2 uses the same fixed three demonstrations for ranking and Stage~1 composition fitting, included in every target training budget. Sampling follows the shared protocol in Appendix~\ref{sec:A.training}, with 54 optimization steps for Stage~1. Stage~2 uses all demonstrations in the corresponding budget. Bank adapters and 75-demonstration target adaptations train for 10 epochs, while 20- and 30-demonstration adaptations train for 15 epochs. Adapter training uses global batch size 64 and equally weighted action and video losses. Each method is evaluated in 10 physical trials per target-data budget.

\section{Function-Structured Adapter Details}
\label{sec:B}

This section gives the detailed module parameterizations and initialization underlying Section~\ref{sec:4.1}.

FastWAM's causal dual-stream backbone blocks future-video-to-action flow, enabling action-only adaptation (Section~\ref{sec:2.1}). Six trainable modules form the video, context, and action routes $\{G_v,B_v\}$, $\{G_c,O_c\}$, and $\{F_a,O_a\}$ for world information, task context, and action transformation (Figure~\ref{fig:2}). Identity or zero-effect initialization preserves the base function and aligned adapter interfaces. Routes follow functional roles. $G_v$ belongs to the video route because it modulates visual information read by action queries, although it lies on the action-query-to-video-value path.

\textbf{Identity-centered value gating.} $G_v$ and $G_c$ apply identity-centered multiplicative gates.
\begin{equation}
\begin{aligned}
G_v\quad& g_v=2\sigma\!\left(\ell_v(X_v;\phi_{G_v})\right), && \widetilde V_{v\rightarrow a}=g_v\odot V_v,\\
G_c\quad& g_c^b=2\sigma\!\left(\ell_c^b(V_{\mathrm{ctx}}^b;\phi_{G_c})\right), && \widetilde V_{\mathrm{ctx}}^b=g_c^b\odot V_{\mathrm{ctx}}^b,\quad b\in\{v,a\}.
\end{aligned}
\end{equation}
Here, $\ell_v$ and $\ell_c^b$ are gate-logit networks, and zero-initialized final projections set $g_v=g_c^b=1$, making the identity-relative residual $(g-1)\odot V$ in Eq.~\eqref{eq:3} initially zero. $G_v$ gates video values for action queries while preserving the causal mask, whereas $G_c$ gates context values in both branches.

\textbf{Additive feature calibration.} $B_v$ adds a correction after the frozen video FFN.
\begin{equation}
\widetilde F_v = F_v + W_{\beta}\operatorname{LN}(H_v).
\end{equation}
A zero-initialized $W_{\beta}$ additively calibrates task-dependent world features with no initial effect.

\textbf{Zero-effect residual adaptation.} We apply a bottleneck residual after action-branch aggregation.
\begin{equation}
\mathcal A(H) = W_{\mathrm{up}} \operatorname{SiLU}\!\left(W_{\mathrm{down}}\operatorname{LN}(H)\right), \qquad
\widetilde H=H+\mathcal A(H).
\end{equation}
Zero-initialized $W_{\mathrm{up}}$ makes the residual initially inactive. We instantiate this form as $O_c$, $F_a$, and $O_a$ for context readout, the action FFN, and action self-attention output. These modules are not independent experts, but jointly define the route-level residual in Eq.~\eqref{eq:3} with other modules on the same route. Historical and new residuals share this parameterization.
\FloatBarrier

\section{Data-Budget Adaptation}
\label{sec:C}

This appendix supplements Section~\ref{sec:5.2} with baseline selection, parameter-controlled comparisons, complete data-budget results, and module-wise ablations.

\subsection{LoRA Baseline Selection}
\label{sec:C.1}

\paragraph{Targeted rank sweep.}

LoRA uses separate ranks and \(\alpha\) values for the action and video branches. Rather than exhaustively searching the two-dimensional grid, we test compact, video-heavy, action-heavy, and substantially larger configurations. Each branch uses \(\alpha\) equal to its rank, so the sweep compares complete branch-capacity allocations rather than isolating rank from \(\alpha\). We order the trials to expose allocation trends and select the baseline by closed-loop success.

\begin{table}[!t]
\caption{\textbf{LoRA targeted rank sweep at 80 demonstrations.} We compare branch ranks, trainable parameters, and SR over 500 LIBERO-Object rollouts. Bold marks the selection.}
\label{tab:C.1}
\centering
\normalsize
\setlength{\tabcolsep}{5pt}
\renewcommand{\arraystretch}{1.16}
\begin{tabular}{@{}ccccccc@{}}
\toprule
\textbf{Action $r$} & \textbf{Video $r$} & \textbf{Action $\alpha$} & \textbf{Video $\alpha$} & \textbf{Params} & \textbf{Successes} & \textbf{SR} \\
\midrule
16 & 4 & 16 & 4 & 30.772M & 437 / 500 & 87.4\% \\
\textbf{32} & \textbf{8} & \textbf{32} & \textbf{8} & \textbf{61.492M} & \textbf{460 / 500} & \textbf{92.0\%} \\
32 & 16 & 32 & 16 & 81.645M & 450 / 500 & 90.0\% \\
32 & 32 & 32 & 32 & 121.949M & 435 / 500 & 87.0\% \\
32 & 64 & 32 & 64 & 202.558M & 432 / 500 & 86.4\% \\
64 & 16 & 64 & 16 & 122.932M & 434 / 500 & 86.8\% \\
8 & 32 & 8 & 32 & 90.983M & 428 / 500 & 85.6\% \\
160 & 40 & 160 & 40 & 307.252M & 429 / 500 & 85.8\% \\
\bottomrule
\end{tabular}

\end{table}
\FloatBarrier

\paragraph{Baseline selection.}

Increasing either branch rank in isolation does not improve the baseline. With action rank fixed at 32 and LR at \(2.5\times10^{-4}\), raising video rank from 16 to 32 and 64 reduces SR from 90.0\% to 87.0\% and 86.4\%. With video rank fixed at 16, raising action rank from 32 to 64 similarly lowers SR from 90.0\% to 86.8\%, showing that simply increasing action-side rank also fails to improve performance. The video-heavy \((8,32)\) and compact \((16,4)\) settings reach only 85.6\% and 87.4\%, so neither skewed allocation nor reduced capacity surpasses the selected configuration. Even \((160,40)\) uses 307.252M parameters but reaches only 85.8\%, confirming that total parameter count is insufficient. We therefore select \((32,8)\) at LR \(3.5\times10^{-4}\), the best trial at 92.0\% SR.

\subsection{Parameter-Controlled Structured Adapter}
\label{sec:C.2}

The full function-structured adapter has approximately 342M trainable parameters. For capacity control, we use a shared full-rank base and an independent rank-128 residual at each layer, reducing the count to 89.256M. All functional insertion points and route organization remain unchanged. This control lets Section~\ref{sec:5.2} separate structured adaptation from added parameter count.

\begin{table}[!t]
\caption{\textbf{Parameter-capacity comparison at 80 demonstrations.} High-capacity and approximately 90M settings report trainable parameters and 500-rollout success.}
\label{tab:C.2}
\centering
\small
\setlength{\tabcolsep}{3.5pt}
\renewcommand{\arraystretch}{1.18}
\begin{tabular}{@{}llccccc@{}}
\toprule
\textbf{Regime} & \textbf{Method} & \textbf{Params} & \textbf{Action $r$} & \textbf{Video $r$} & \textbf{Successes} & \textbf{SR} \\
\midrule
\textbf{High-cap. ($\sim$300M)} & Structured adapter & \textbf{342.0M} & --- & --- & 486 / 500 & \textbf{97.2\%} \\
 & LoRA & 307.252M & 160 & 40 & 429 / 500 & 85.8\% \\
\textbf{Matched ($\sim$90M)} & Compressed structured adapter & \textbf{89.256M} & --- & --- & 480 / 500 & \textbf{96.0\%} \\
 & LoRA & 81.645M & 32 & 16 & 450 / 500 & 90.0\% \\
\bottomrule
\end{tabular}

\end{table}
\FloatBarrier

\subsection{Complete Data-Budget Results}
\label{sec:C.3}

Section~\ref{sec:5.2} compares methods from the same spatial anchor. We add full fine-tuning without the anchor, with and without $G_v$, to isolate initialization and adaptation structure across data budgets.

\begin{figure}[!t]
\centering
\includegraphics[width=\linewidth,height=.73\textheight,keepaspectratio]{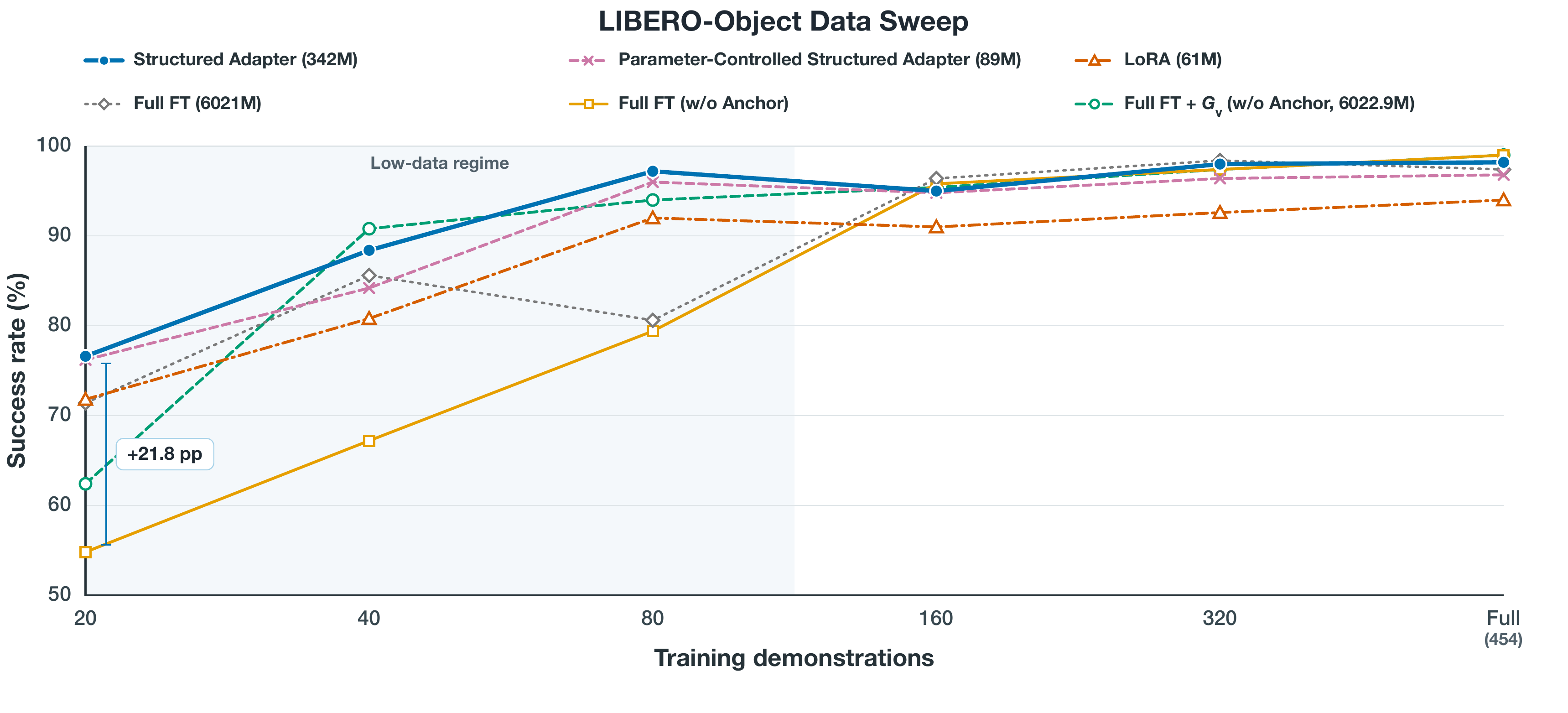}
\caption{\textbf{Complete LIBERO-Object data-budget sweep.} Six variants span 20--454 demonstrations. Four use the spatial anchor, while two omit it and one adds $G_v$. Shading marks 20--80.}
\label{fig:C.1}
\end{figure}
\FloatBarrier

\begin{table}[!t]
\caption{\textbf{Complete LIBERO-Object data-budget sweep.} Six settings report initialization, trainable parameters, and success (\%). Spatial denotes the anchor, none its omission, and Full 454 demonstrations.}
\label{tab:C.3}
\centering
\normalsize
\setlength{\tabcolsep}{3pt}
\renewcommand{\arraystretch}{1.18}
\begin{tabular}{@{}llrrrrrrr@{}}
\toprule
\textbf{Method} & \textbf{Init.} & \textbf{Params} & \textbf{20} & \textbf{40} & \textbf{80} & \textbf{160} & \textbf{320} & \textbf{Full (454)} \\
\midrule
\textbf{Structured adapter} & Spatial & 342M & \textbf{76.6} & \textbf{88.4} & \textbf{97.2} & 95.0 & 98.0 & 98.2 \\
Compressed structured adapter & Spatial & 89.3M & 76.2 & 84.2 & 96.0 & 94.8 & 96.4 & 96.8 \\
LoRA & Spatial & 61.5M & 71.8 & 80.8 & 92.0 & 91.0 & 92.6 & 94.0 \\
Full fine-tuning & Spatial & 6020.7M & 71.4 & 85.6 & 80.6 & \textbf{96.4} & \textbf{98.4} & 97.4 \\
Full fine-tuning & none & 6020.7M & 54.8 & 67.2 & 79.4 & 95.8 & 97.4 & \textbf{99.0} \\
Full fine-tuning + $G_v$ & none & 6022.9M & 62.4 & \textbf{90.8} & 94.0 & 95.4 & 97.4 & \textbf{99.0} \\
\bottomrule
\end{tabular}

\end{table}
\FloatBarrier

\noindent\textbf{1. Anchor initialization.}\par

\noindent\textbf{1) The spatial anchor improves the low-data starting point of full fine-tuning.} We compare identical parameter spaces with and without spatial-anchor initialization. The anchor gains 16.6 pp and 18.4 pp with 20 and 40 demonstrations, while the curves converge at larger budgets. It therefore improves the adaptation starting point and low-data sample efficiency rather than the data-rich ceiling. The comparison in Section~\ref{sec:5.2} includes this initialization benefit for full fine-tuning.

\begin{table}[!t]
\caption{\textbf{Effect of the spatial anchor on full fine-tuning.} Closed-loop success rates (\%) across budgets. The anchor gain is the difference (pp) between using and omitting the spatial anchor.}
\label{tab:C.4}
\centering
\normalsize
\setlength{\tabcolsep}{5pt}
\renewcommand{\arraystretch}{1.16}
\begin{tabular}{@{}lrrrrrr@{}}
\toprule
\textbf{Method} & \textbf{20} & \textbf{40} & \textbf{80} & \textbf{160} & \textbf{320} & \textbf{Full (454)} \\
\midrule
Full FT w/ spatial anchor & 71.4 & 85.6 & 80.6 & 96.4 & 98.4 & 97.4 \\
Full FT w/o spatial anchor & 54.8 & 67.2 & 79.4 & 95.8 & 97.4 & 99.0 \\
\textbf{Anchor gain} & \textbf{+16.6} & \textbf{+18.4} & +1.2 & +0.6 & +1.0 & $-$1.6 \\
\bottomrule
\end{tabular}

\end{table}
\FloatBarrier

\noindent\textbf{2) Joint WAM--adapter pretraining does not provide a better cross-task initialization.} We jointly train the WAM and full structured adapter on Spatial, then initialize Object adaptation from both sets of weights. During target adaptation, the WAM backbone is frozen and only the adapter and corresponding input-side encoders are trained. The control uses the same spatial anchor with the identity or zero-effect adapter initialization from Section~\ref{sec:4.1}. Joint pretraining falls below the control by 4.2 pp with 20 demonstrations and 3.0 pp with 80. Prelearning adapter parameters therefore does not inherently improve the target-task starting point. Zero-effect initialization instead initially preserves the anchor and a clear anchor-relative residual interpretation.

\begin{table}[!t]
\caption{\textbf{Structured adapter initialization comparison.} Identity or zero-effect initialization is compared with joint WAM--adapter pretraining at 20 and 80 demonstrations. Difference is the latter minus the former.}
\label{tab:C.5}
\centering
\normalsize
\setlength{\tabcolsep}{7pt}
\renewcommand{\arraystretch}{1.18}
\begin{tabular}{@{}lcc@{}}
\toprule
\textbf{Initialization} & \textbf{20 demos} & \textbf{80 demos} \\
\midrule
Spatial anchor + identity / zero-effect adapter & \textbf{76.6\%} & \textbf{97.2\%} \\
Jointly pretrained Spatial WAM + adapter & 72.4\% & 94.2\% \\
Difference (jointly pretrained $-$ control) & $-$4.2 pp & $-$3.0 pp \\
\bottomrule
\end{tabular}

\end{table}
\FloatBarrier

\noindent\textbf{2. Video-to-action value gate.}\par

\textbf{The video-to-action value gate improves full fine-tuning when target data are limited.} We add $G_v$ to full fine-tuning without the spatial anchor, isolating its modulation of video values read by action queries. It improves success by 7.6 pp, 23.6 pp, and 14.6 pp with 20, 40, and 80 demonstrations, with the largest gain at 40. The advantage disappears once full fine-tuning approaches saturation from 160 demonstrations onward. Thus, action-query-specific video-value modulation remains effective even when the full backbone is trainable. Its explicit interface improves low-data optimization until sufficient data let the original parameters learn similar adjustments.

\begin{table}[!t]
\caption{\textbf{Independent contribution of the video-to-action value gate.} Full fine-tuning with and without $G_v$, both without the spatial anchor. Success rates are in \% and $G_v$ gains in pp.}
\label{tab:C.6}
\centering
\normalsize
\setlength{\tabcolsep}{5pt}
\renewcommand{\arraystretch}{1.16}
\begin{tabular}{@{}lrrrrrr@{}}
\toprule
\textbf{Method} & \textbf{20} & \textbf{40} & \textbf{80} & \textbf{160} & \textbf{320} & \textbf{Full (454)} \\
\midrule
Full FT w/o anchor & 54.8 & 67.2 & 79.4 & 95.8 & 97.4 & 99.0 \\
Full FT + $G_v$ w/o anchor & 62.4 & 90.8 & 94.0 & 95.4 & 97.4 & 99.0 \\
\textbf{$G_v$ gain} & \textbf{+7.6} & \textbf{+23.6} & \textbf{+14.6} & $-$0.4 & 0.0 & 0.0 \\
\bottomrule
\end{tabular}

\end{table}
\FloatBarrier

\noindent\textbf{3. PEFT scaling.}\par

\textbf{Structured adaptation continues to scale after LoRA reaches an early plateau.} LoRA rises from 71.8\% with 20 demonstrations to 92.0\% with 80, then remains around 91.0--94.0\%. The full structured adapter reaches 97.2\% with 80 and stays near saturation. Its 89.3M compressed variant still exceeds LoRA by 2.8--4.4 pp at every budget. Together with the approximately 90M comparison in Appendix~\ref{sec:C.2}, this shows that parameter count alone cannot explain the scaling gap.

\begin{table}[!t]
\caption{\textbf{Data-budget scaling of compressed structured adaptation and LoRA.} We report closed-loop success across budgets and the compressed adapter's gain over LoRA in pp.}
\label{tab:C.7}
\centering
\normalsize
\setlength{\tabcolsep}{5pt}
\renewcommand{\arraystretch}{1.16}
\begin{tabular}{@{}lrrrrrr@{}}
\toprule
\textbf{Method} & \textbf{20} & \textbf{40} & \textbf{80} & \textbf{160} & \textbf{320} & \textbf{Full (454)} \\
\midrule
Compressed structured adapter (89.3M) & 76.2 & 84.2 & 96.0 & 94.8 & 96.4 & 96.8 \\
LoRA (61.5M) & 71.8 & 80.8 & 92.0 & 91.0 & 92.6 & 94.0 \\
\textbf{Difference} & \textbf{+4.4} & \textbf{+3.4} & \textbf{+4.0} & \textbf{+3.8} & \textbf{+3.8} & \textbf{+2.8} \\
\bottomrule
\end{tabular}

\end{table}
\FloatBarrier

\subsection{Module-Wise Ablation}
\label{sec:C.4}

We conduct module-wise ablations with 80 demonstrations, using the same untuned learning rate of $10^{-4}$ for every configuration. Section~\ref{sec:5.2} and Appendix~\ref{sec:C.3} use tuned settings, so their absolute success rates are not directly comparable with the values here. We therefore interpret matched differences within this ablation. Starting from input-side encoders, we progressively add $F_a$ and $O_a$ on the action route, $G_v$ and $B_v$ on the video route, and $G_c$ and $O_c$ on the context route. Every configuration is trained independently from the same spatial anchor rather than continued from the preceding checkpoint, so each increment compares matched structural expansions.

\textbf{The action and video routes establish target behavior jointly.} Input-side alignment alone yields 0.0\% success. Adding $F_a$ and $O_a$ raises it to 19.8\% and 30.2\%, progressively establishing adaptation along the action path. Adding $G_v$ then raises success to 72.0\%, and $B_v$ further increases it to 88.0\%. Since $G_v$ does not enable success when added directly to the input-only setting, its gain depends on an existing action path. Action transformation and world-information adaptation are both necessary.

\begin{table}[!t]
\caption{\textbf{Module-wise ablation of the function-structured adapter.} All configurations are trained independently from the same spatial anchor with 80 demonstrations and an untuned learning rate of $10^{-4}$. Check marks indicate enabled modules, and $\Delta$ SR is the change from the preceding row (pp).}
\label{tab:C.8}
\centering
\normalsize
\setlength{\tabcolsep}{3pt}
\renewcommand{\arraystretch}{1.18}
\begin{tabular}{@{}lccccccrrr@{}}
\toprule
\textbf{Configuration} & \textbf{$F_a$} & \textbf{$O_a$} & \textbf{$G_v$} & \textbf{$B_v$} & \textbf{$G_c$} & \textbf{$O_c$} & \textbf{Params} & \textbf{SR} & \textbf{$\Delta$ SR} \\
\midrule
Input encoders only &  &  &  &  &  &  & 0.045M & 0.0\% & --- \\
+ action FFN & \(\checkmark\) &  &  &  &  &  & 16M & 19.8\% & +19.8 pp \\
+ action attn-out & \(\checkmark\) & \(\checkmark\) &  &  &  &  & 24M & 30.2\% & +10.4 pp \\
+ V2A value gate & \(\checkmark\) & \(\checkmark\) & \(\checkmark\) &  &  &  & 26M & 72.0\% & +41.8 pp \\
+ video FFN beta & \(\checkmark\) & \(\checkmark\) & \(\checkmark\) & \(\checkmark\) &  &  & 309M & 88.0\% & +16.0 pp \\
+ context value gate & \(\checkmark\) & \(\checkmark\) & \(\checkmark\) & \(\checkmark\) & \(\checkmark\) &  & 334M & 83.8\% & $-$4.2 pp \\
+ context readout & \(\checkmark\) & \(\checkmark\) & \(\checkmark\) & \(\checkmark\) & \(\checkmark\) & \(\checkmark\) & 342M & \textbf{93.4\%} & \textbf{+9.6 pp} \\
\bottomrule
\end{tabular}

\end{table}
\FloatBarrier

\textbf{The context route requires coordinated value selection and readout.} On the four-module action-and-video base at 88.0\%, $G_c$ alone lowers success to 83.8\% and $O_c$ alone gives a limited gain to 89.6\%. Their combination reaches 93.4\%, the highest result. The two modules therefore form complementary interfaces. When $G_c$ changes context value selection, $O_c$ must adapt the readout.

\begin{table}[!t]
\caption{\textbf{Composition ablation for context modules.} With $G_v+B_v+F_a+O_a$ fixed, we add $G_c$, $O_c$, or both. SR is closed-loop success rate with 80 demonstrations.}
\label{tab:C.9}
\centering
\normalsize
\setlength{\tabcolsep}{8pt}
\renewcommand{\arraystretch}{1.18}
\begin{tabular}{@{}lc@{}}
\toprule
\textbf{Context variant} & \textbf{SR} \\
\midrule
Base only & 88.0\% \\
Base $+G_c$ & 83.8\% \\
Base $+O_c$ & 89.6\% \\
Base $+G_c+O_c$ & \textbf{93.4\%} \\
\bottomrule
\end{tabular}

\end{table}
\FloatBarrier

At the route level, performance progresses as input only (0.0\%) $\rightarrow$ action (30.2\%) $\rightarrow$ action+video (88.0\%) $\rightarrow$ action+video+context (93.4\%). The three routes are therefore complementary.

\newpage
\begin{figure}[!t]
\centering
\includegraphics[width=\linewidth,height=.73\textheight,keepaspectratio]{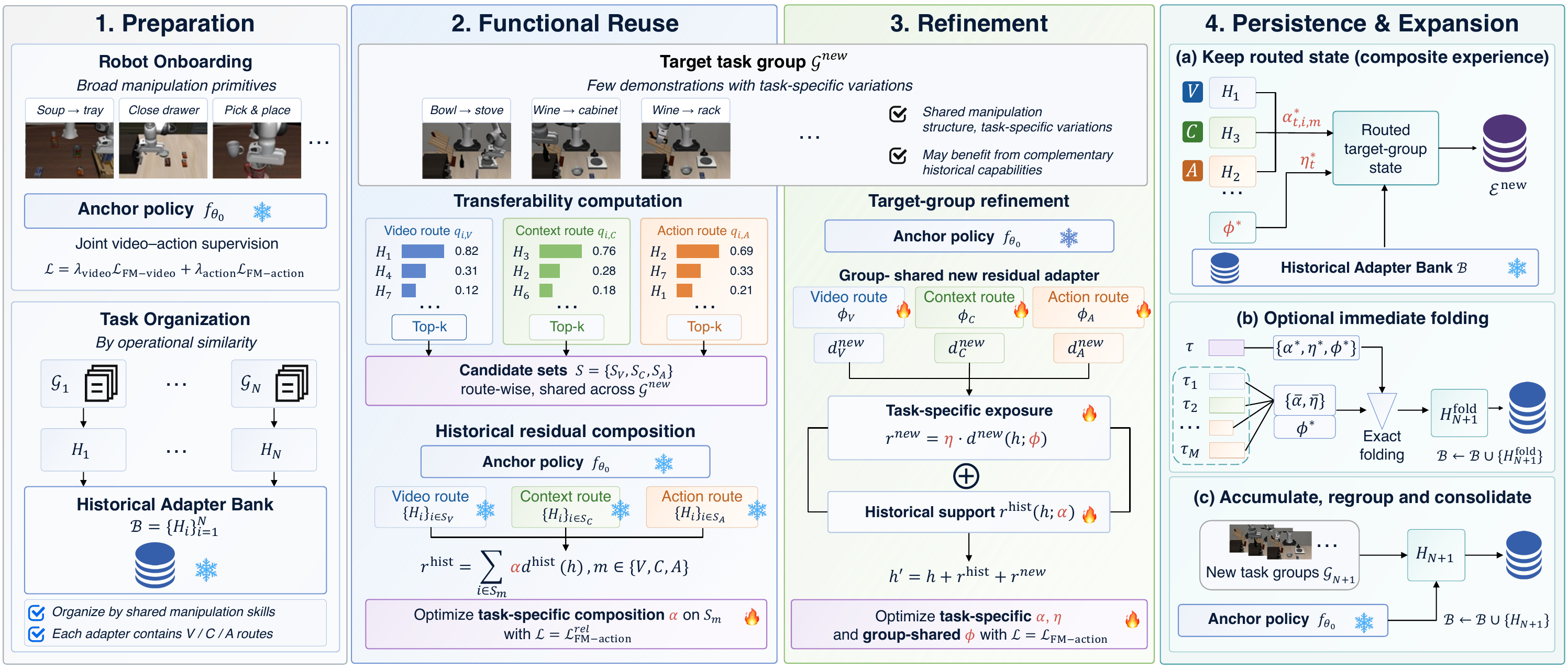}
\vspace{-6pt}
\caption{\textbf{Detailed \rw deployment lifecycle.} Task-group adapters build the historical bank from the anchor. For few-shot targets, \rw recombines bank residuals across video, context, and action routes, learns missing capabilities, and supports folding or group-level consolidation.}
\label{fig:D.lifecycle}
\vspace{-6pt}
\end{figure}
\FloatBarrier

\section{History-Aware Adaptation Analysis}
\label{sec:D}

Appendix~\ref{sec:D} adds fixed candidate budgets, one RoboCasa365 routing result, rankings, $q$-sampling stability, and per-task costs to Sections~\ref{sec:5.3}--\ref{sec:5.4}. Section~\ref{sec:5.4.3} gives the full exposure comparison.

\subsection{Complete History-Aware Results}
\label{sec:D.1}

Table~\ref{tab:D.1} adds all controls and fixed Top-2 and Top-4 variants to Section~\ref{sec:5.3}. FGS shares candidates, composition, and exposure; TSE makes only exposure task-specific. GSC also makes composition task-specific, and TSC makes all three task-specific. For seeds 42--44, each subtask uses 50 rollouts. We report the mean and sample standard deviation, with task-weighted Overall over 35 tasks.

\begin{table}[!t]
\caption{\textbf{Complete history-aware results and controls.} Mean $\pm$ sample SD (\%) over seeds 42--44 with 50 rollouts per subtask. Overall is task-weighted.}
\label{tab:D.1}
\centering
\scriptsize
\setlength{\tabcolsep}{4.5pt}
\renewcommand{\arraystretch}{1.04}
\begin{tabular*}{\linewidth}{@{\extracolsep{\fill}}lrrrrrrr@{}}
\toprule
\textbf{Method} & \textbf{Spatial (10)} & \textbf{Object (10)} & \textbf{Goal-Pl. (6)} & \textbf{Long-A (3)} & \textbf{Long-B (4)} & \textbf{Long-C (2)} & \textbf{Overall (35)} \\
\midrule
\multicolumn{8}{@{}l}{\textit{No historical experience}} \\
Anchor & 0.0 $\pm$ 0.0 & 0.0 $\pm$ 0.0 & 0.0 $\pm$ 0.0 & 0.0 $\pm$ 0.0 & 0.0 $\pm$ 0.0 & 0.0 $\pm$ 0.0 & 0.0 $\pm$ 0.0 \\
Full fine-tuning & 63.0 $\pm$ 0.5 & 83.6 $\pm$ 0.5 & 80.0 $\pm$ 0.7 & 35.3 $\pm$ 1.3 & 24.0 $\pm$ 1.5 & 10.0 $\pm$ 0.0 & 61.9 $\pm$ 0.4 \\
Fresh LoRA & 58.6 $\pm$ 0.2 & 72.6 $\pm$ 0.4 & 59.3 $\pm$ 0.6 & 22.0 $\pm$ 1.8 & 27.5 $\pm$ 0.9 & 13.0 $\pm$ 1.0 & 53.4 $\pm$ 0.4 \\
Fresh structured adapter & 68.0 $\pm$ 0.5 & 72.6 $\pm$ 0.2 & 75.0 $\pm$ 0.3 & 18.7 $\pm$ 0.0 & 26.5 $\pm$ 1.3 & 5.0 $\pm$ 1.0 & 57.9 $\pm$ 0.2 \\
\midrule
\multicolumn{8}{@{}l}{\textit{Pooled historical data}} \\
Pooled-adapter init. & 65.6 $\pm$ 0.4 & 72.6 $\pm$ 0.6 & \textbf{85.0 $\pm$ 0.9} & 43.3 $\pm$ 1.2 & \textbf{62.5 $\pm$ 0.5} & 20.0 $\pm$ 1.0 & 66.1 $\pm$ 0.2 \\
\midrule
\multicolumn{8}{@{}l}{\textit{Modular historical reuse (\rw variants)}} \\
New residual only & 39.6 $\pm$ 0.6 & 59.0 $\pm$ 0.3 & 27.7 $\pm$ 0.6 & 5.3 $\pm$ 1.8 & 15.0 $\pm$ 1.0 & 8.0 $\pm$ 1.0 & 35.5 $\pm$ 0.2 \\
Bank composition only & 3.0 $\pm$ 0.2 & 0.0 $\pm$ 0.0 & 0.0 $\pm$ 0.0 & 0.0 $\pm$ 0.0 & 0.0 $\pm$ 0.0 & 0.0 $\pm$ 0.0 & 0.9 $\pm$ 0.1 \\
Scale-matched random bank & 56.5 $\pm$ 0.1 & 68.0 $\pm$ 0.3 & 84.2 $\pm$ 0.3 & 33.3 $\pm$ 3.1 & 33.8 $\pm$ 0.6 & 0.0 $\pm$ 0.0 & 56.7 $\pm$ 0.1 \\
Random candidates & 70.0 $\pm$ 0.5 & 82.0 $\pm$ 0.3 & 71.7 $\pm$ 0.6 & 48.7 $\pm$ 1.3 & 44.0 $\pm$ 1.0 & 13.0 $\pm$ 1.7 & 65.7 $\pm$ 0.2 \\
Whole-adapter WQ Top-4 & 62.8 $\pm$ 0.3 & 75.4 $\pm$ 0.3 & 67.0 $\pm$ 0.8 & 49.3 $\pm$ 3.1 & 47.0 $\pm$ 1.8 & 15.0 $\pm$ 3.0 & 61.4 $\pm$ 0.1 \\
\rw (FGS) & 60.0 $\pm$ 0.5 & 81.6 $\pm$ 0.5 & 44.3 $\pm$ 0.7 & 52.0 $\pm$ 0.7 & 36.5 $\pm$ 1.5 & 18.0 $\pm$ 1.0 & 57.7 $\pm$ 0.3 \\
\rw (TSE) & 61.6 $\pm$ 0.4 & 85.0 $\pm$ 0.0 & 44.3 $\pm$ 1.0 & 46.7 $\pm$ 1.2 & 34.0 $\pm$ 0.5 & 23.0 $\pm$ 1.0 & 58.7 $\pm$ 0.2 \\
\textbf{\rw (GSC, Top-2)} & 72.6 $\pm$ 0.4 & 87.0 $\pm$ 0.5 & 71.7 $\pm$ 0.7 & 40.0 $\pm$ 1.8 & 54.0 $\pm$ 1.3 & 5.0 $\pm$ 1.7 & 67.8 $\pm$ 0.2 \\
\textbf{\rw (GSC, Top-4)} & \textbf{78.0 $\pm$ 0.2} & 85.6 $\pm$ 0.5 & 76.7 $\pm$ 0.0 & 56.7 $\pm$ 0.7 & 50.0 $\pm$ 1.3 & \textbf{30.0 $\pm$ 1.7} & \textbf{72.2 $\pm$ 0.5} \\
\textbf{\rw (TSC, Top-2)} & 76.0 $\pm$ 0.4 & \textbf{89.0 $\pm$ 0.3} & \textbf{87.7 $\pm$ 0.3} & 48.7 $\pm$ 1.8 & 54.0 $\pm$ 1.0 & 3.0 $\pm$ 1.0 & \textbf{72.7 $\pm$ 0.3} \\
\textbf{\rw (TSC, Top-4)} & 74.6 $\pm$ 0.5 & 78.0 $\pm$ 0.5 & 84.3 $\pm$ 0.3 & \textbf{58.7 $\pm$ 1.8} & \textbf{59.0 $\pm$ 0.5} & 13.0 $\pm$ 1.0 & 70.6 $\pm$ 0.3 \\
\bottomrule
\end{tabular*}

\vspace{-4pt}
\end{table}

\textbf{Candidate width and personalization favor different groups.} Relative to Top-2, GSC Top-4 gains 4.4 pp Overall through Long-A and Long-C gains of 16.7 and 25.0 pp, despite lower Object and Long-B success. TSC Top-4 gains 10.0, 5.0, and 10.0 pp on Long-A, Long-B, and Long-C, but loses 11.0 pp on Object and 3.4 pp on Goal-Placement, leaving Top-2 best Overall at 72.7\%. At Top-2, TSC raises Goal-Placement, Long-A, and Overall by 16.0, 8.7, and 4.9 pp over GSC.

\textbf{Route-wise historical support also improves the RoboCasa365 target.} We evaluate the single held-out ArrangeBreadBasket task with 20 demonstrations and a bank of six frozen task adapters sharing an anchor trained on pretrain-composite and atomic data. GSC ranks the bank separately on the video, context, and action routes using a fixed five-demonstration subset of the same target data, selects Top-2 per route, and refines the composition coefficients, new-residual exposure, and fresh residual on all 20 demonstrations. The single-task group thus has one route-wise composition and exposure state. Its 62.0\% action-loss-best result exceeds fresh adapter and LoRA references by 10.0 and 14.0 pp.

\begin{table}[!t]
\caption{\textbf{RoboCasa365 single-task routing with 20 demonstrations.} All methods adapt to ArrangeBreadBasket and use 50 closed-loop episodes. The historical bank contains six frozen task adapters. Baseline rows are previously reported reference runs.}
\label{tab:D.robocasa-routing}
\centering
\renewcommand{\arraystretch}{1.08}
\setlength{\tabcolsep}{7pt}
\begin{tabular}{@{}lcccc@{}}
\toprule
\textbf{Method} & \textbf{Historical support} & \textbf{Demos} & \textbf{SR (\%)} & \textbf{$\Delta$ Fresh (pp)} \\
\midrule
Fresh structured adapter & None & 20 & 52.0 & ref. \\
LoRA & None & 20 & 48.0 & $-4.0$ \\
\rw (GSC Top-2) & 6-adapter bank & 20 & \textbf{62.0} & \textbf{$+10.0$} \\
\bottomrule
\end{tabular}

\end{table}

\subsection{Ordered Candidate Rankings}
\label{sec:D.2}

Section~\ref{sec:5.4.2} compares historical support construction on Long-B. Table~\ref{tab:D.2} gives each complete descending ranking; Top-$K$ takes its first $K$ entries, avoiding repeated nested sets.

\textbf{GSC represents support unavailable to a shared whole-adapter ranking.} It ranks routes separately, whereas WQ and TE share one ranking. GSC Top-2 yields H2, H5, H6, H9, and H12; WQ Top-6 yields H6, H11, H12, H8, H2, and H1. Each list deterministically defines every Top-$K$ set.

\begin{table}[!t]
\caption{\textbf{Historical candidate rankings on Long-B.} Top-$K$ takes each list's first $K$ entries. GSC ranks routes independently; WQ and TE share one ranking.}
\label{tab:D.2}
\centering
\small
\setlength{\tabcolsep}{3.5pt}
\renewcommand{\arraystretch}{1.08}
\begin{tabular}{@{}lll>{\raggedright\arraybackslash}p{8.2cm}@{}}
\toprule
\textbf{Method} & \textbf{Organization} & \textbf{Route} & \textbf{Ordered candidates, highest to lowest} \\
\midrule
GSC & Route-wise & video & H6 $\rightarrow$ H9 $\rightarrow$ H8 $\rightarrow$ H1 \\
GSC & Route-wise & context & H12 $\rightarrow$ H2 $\rightarrow$ H6 $\rightarrow$ H7 \\
GSC & Route-wise & action & H6 $\rightarrow$ H5 $\rightarrow$ H8 $\rightarrow$ H9 \\
WQ & Shared V/C/A & all & H6 $\rightarrow$ H11 $\rightarrow$ H12 $\rightarrow$ H8 $\rightarrow$ H2 $\rightarrow$ H1 $\rightarrow$ H10 $\rightarrow$ H9 \\
TE & Shared V/C/A & all & H15 $\rightarrow$ H8 $\rightarrow$ H10 $\rightarrow$ H7 \\
\bottomrule
\end{tabular}

\vspace{-4pt}
\end{table}
\FloatBarrier

\subsection{Sampling Stability of Route-Wise Transferability}
\label{sec:q_sampling_stability}

We examine whether target-loss-driven transferability is sensitive to the stochastic support used to estimate $q$. On LIBERO-90 Development Split Task~9, we vary either the NoisePack or the temporal-stratified window manifest while keeping the downstream Stage~1 and Stage~2 configurations fixed. Each manifest has 24 windows, one uniformly sampled from each of eight temporal bins in three demonstrations. W0/all is the reference condition. NP0--NP2 use one of the three fixed NoisePacks individually on W0, while W1/all and W2/all change only the window manifest. In every condition, $q$ ranks H1--H15 independently on the video, context, and action routes before Top-4 selection.

\begin{table}[!t]
\vspace{-8pt}
\centering
\caption{\textbf{Sampling stability of target-loss-driven transferability on LIBERO-90 Development Split Task~9.} Top-4 overlap and Kendall's $\tau_b$ are averaged across video, context, and action routes. Kendall's $\tau_b$ is computed on the complete H1--H15 ranking.}
\label{tab:q_sampling_stability}
\small
\begin{minipage}[t]{0.49\linewidth}
\centering
\textbf{(a) Candidate and ranking stability}

\vspace{2pt}
\setlength{\tabcolsep}{5pt}
\renewcommand{\arraystretch}{1.10}
\begin{tabular}{@{}lcc@{}}
\toprule
\textbf{Pair} & \textbf{Top-4} & \textbf{Kendall} \\
 & \textbf{overlap} & $\boldsymbol{\tau_b}$ \\
\midrule
\multicolumn{3}{l}{\textit{NoisePack}} \\
NP0--NP1 & 75.0\% & 0.511 \\
NP0--NP2 & 83.3\% & 0.714 \\
NP1--NP2 & 83.3\% & 0.657 \\
\addlinespace[2pt]
\multicolumn{3}{l}{\textit{Window subset}} \\
W0--W1 & 83.3\% & 0.683 \\
W0--W2 & 83.3\% & 0.740 \\
W1--W2 & 75.0\% & 0.765 \\
\bottomrule
\end{tabular}
\end{minipage}
\hfill
\begin{minipage}[t]{0.47\linewidth}
\centering
\textbf{(b) Downstream success variation}

\vspace{2pt}
\setlength{\tabcolsep}{5pt}
\renewcommand{\arraystretch}{1.36}
\begin{tabular}{@{}lcc@{}}
\toprule
\textbf{$q$ condition} & \textbf{50-state} & \textbf{80-rollout} \\
 & \textbf{SR} & \textbf{SR} \\
\midrule
W0 / all & 96.0\% & 96.3\% \\
W0 / NP0 & 94.0\% & 93.8\% \\
W0 / NP1 & 96.0\% & 95.0\% \\
W0 / NP2 & 96.0\% & 93.8\% \\
W1 / all & 96.0\% & 95.0\% \\
W2 / all & 92.0\% & 91.3\% \\
\bottomrule
\end{tabular}
\end{minipage}

\vspace{-4pt}
\end{table}

\textbf{Top-4 support is more stable than the complete ranking.} Across NoisePack pairs, mean route-wise Top-4 overlap is 75.0--83.3\%, while Kendall's $\tau_b$ over the full H1--H15 rankings is 0.511--0.714. Changing the window manifest gives the same 75.0--83.3\% overlap, with $\tau_b$ of 0.683--0.765. The most sensitive individual comparison is NP0 versus NP1 on the video route, where three of four Top-4 candidates remain shared despite $\tau_b=0.219$. Thus, changes in the complete ordering do not necessarily replace most of the candidate support used for composition.

\textbf{Downstream performance remains comparatively stable.} On the 50 official unique states, success varies by 2.0 pp across single-NoisePack conditions and 4.0 pp across window manifests. The paired 80-rollout evaluation gives corresponding ranges of 1.3 and 5.0 pp. W0/all is highest or tied highest in both. Sampling therefore affects the final policy only modestly on this task, with temporal-window sampling contributing more variation than NoisePack choice.

The 50-state evaluation is the primary closed-loop result. The 80-rollout evaluation also varies action-sampling randomness while reusing physical initial states. This mechanism-level audit tests sampling sensitivity on one LIBERO-90 Development Split task and one downstream seed.

\subsection{Single-Task Adaptation Cost}
\label{sec:D.4}

We report a representative per-task cost profile on LIBERO-90 Development Split Task~9 using {8 $\times$ A100-SXM4-80GB} GPUs. Its Stage~2 schedule differs from the main evaluation protocol.

\textbf{Profiling configuration.} Following Appendix~\ref{sec:A.training}, fit3 uses 24 unique windows with 3 NoisePacks each and selects Top-4 independently per route. Stage~1 runs 108 steps. For profiling, Stage~2 fixes historical composition and runs for 10 epochs (120 steps total) with per-GPU/global batch size 4/32.

\begin{table}[!t]
\vspace{-8pt}
\caption{\textbf{Core-stage runtime and peak memory for the single-task profiling configuration.} Stage totals are wall-clock times. Mean step times cover Stage 1 optimization and the Stage 2 critical path. Total runtime also includes setup, data preparation, anchor evaluation, and transitions.}
\label{tab:D.4}
\centering
\normalsize
\setlength{\tabcolsep}{7pt}
\renewcommand{\arraystretch}{1.08}
\begin{tabular}{@{}lrrr@{}}
\toprule
\textbf{Stage} & \textbf{Wall time (s)} & \textbf{Mean step (s)} & \textbf{Peak memory (GiB)} \\
\midrule
Stage 0: $q$ computation & 185.3 & --- & 71.3 (video route) \\
Stage 1: functional reuse & 339.3 & 2.758 & 39.0 \\
Stage 2: target-group refinement & 582.2 & 2.921 & 33.7 \\
\bottomrule
\end{tabular}

\end{table}
\FloatBarrier

\subsection{Exposure Controls with and without History}
\label{sec:D.5}

New-residual-only removes history but retains task-specific learnable exposure, initialized at 0.1. Fresh adaptation trains the same group-shared residual with $\eta=1$. The full method learns $\eta_t\approx0.06\text{--}0.10$. Table~\ref{tab:exposure-history-controls} compares both settings with and without history.

\begin{table}[!t]
\caption{\textbf{Exposure controls with and without historical support.} Entries are closed-loop success rates (\%). Learned exposure is initialized at 0.1. No history with fixed $\eta=1$ is fresh structured adaptation. The best result in each group is bold.}
\label{tab:exposure-history-controls}
\centering
\begingroup
\small
\setlength{\tabcolsep}{7pt}
\begin{tabular}{@{}lcccc@{}}
\toprule
& \multicolumn{2}{c}{No history} & \multicolumn{2}{c}{With history} \\
\cmidrule(lr){2-3}\cmidrule(lr){4-5}
Target group & Learned $\eta$ & Fixed $\eta=1$ & Learned $\eta$ & Fixed $\eta=1$ \\
\midrule
Object & 59.0 & 72.6 & \textbf{85.6} & 65.4 \\
Goal-Placement & 27.7 & 75.0 & 76.7 & \textbf{85.0} \\
Long-C & 8.0 & 5.0 & \textbf{30.0} & 5.0 \\
\bottomrule
\end{tabular}
\endgroup
\end{table}

Without history, fixing $\eta=1$ raises success from 59.0\% to 72.6\% on Object and from 27.7\% to 75.0\% on Goal-Placement, recovering fresh adaptation. These gains show that the gap depends on exposure settings even with the same residual architecture. Long-C does not benefit (8.0\% to 5.0\%).

Object reverses its preference with history: learned exposure achieves 85.6\%, compared with 65.4\% under $\eta=1$. Long-C likewise favors learned exposure with history, whereas Goal-Placement favors full exposure. New-residual-only measures history removal under the full method's exposure setting, while fresh adaptation is the standalone baseline.

\subsection{Historical-Bank Size and Candidate Interference}
\label{sec:bank-size}

We vary the historical-bank size from 4 to 15 under the same target-adaptation protocol. Table~\ref{tab:bank-size} shows that a larger bank does not monotonically improve success: Long-C performs best with 15 adapters, whereas Long-B peaks with 8.

\begin{table}[!t]
\centering
\caption{\textbf{Historical-bank size sensitivity.} Closed-loop success rates (\%) with different numbers of available historical adapters. The best result within each target group is bold.}
\label{tab:bank-size}
{\small
\setlength{\tabcolsep}{12pt}
\begin{tabular}{@{}lrrrr@{}}
\toprule
Target group & Bank 4 & Bank 8 & Bank 12 & Bank 15 \\
\midrule
Long-C & 19.0 & 14.0 & 22.0 & \textbf{30.0} \\
Long-B & 38.5 & \textbf{56.5} & 44.0 & 50.0 \\
\bottomrule
\end{tabular}}
\end{table}

\textbf{Candidate changes interact with composition and refinement.} For Long-B, increasing the bank from 8 to 12 reduces success by 12.5 pp. H1 replaces H3 on the video route, and H2 replaces H9 on the context route, both with higher group-level first-order scores. Yet the black-bowl task favors H3 over H1 (task-level $q$: 0.355 versus 0.190), and its success drops by 25.0 pp. The moka-pot task also loses 20.0 pp despite higher task-level scores for the new candidates. Learned compositions change across all three routes, while the new residual is shared and jointly optimized across tasks. Final success therefore depends jointly on candidate selection, composition, and shared refinement, rather than first-order scores alone.

These results motivate task groups with compatible functional transfer and refinement requirements, beyond similarity in operation semantics. They characterize adaptation with different fixed banks, rather than a sequence of continual bank-expansion steps. The persistence and expansion mechanisms are examined separately in Appendix~\ref{sec:F}.
\FloatBarrier

\subsection{Historical Support in Real-Robot Adaptation}
\label{sec:real-robot-support}

\textbf{Selected historical support.} Under the protocol in Appendix~\ref{sec:A.2}, Table~\ref{tab:real-routes} lists the route-wise Top-2 candidates in ranking order. In the 75-demonstration setting, we also use all 75 trajectories for ranking and Stage~1 fitting: both this variant and the fixed-three variant achieve 10/10 physical successes, with identical candidate selections and ordering in every route. H3 shares the manipulated object with the target, whereas H4 shares placement onto a box. H2 supplies another placement task. These correspondences are consistent with combining related experience across routes.

\begin{table}[!t]
\centering
\caption{\textbf{Historical support for tape-on-box.} Both support sizes yield the same ranking. H1--H4 refer to the historical tasks in Figure~\ref{fig:real-task-layouts}.}
\label{tab:real-routes}
{\small
\begin{tabular}{lll}
\toprule
Route & First candidate & Second candidate \\
\midrule
Video (V) & H4: Remote control onto box & H3: Tape into box \\
Context (C) & H3: Tape into box & H2: Black box onto pink label \\
Action (A) & H3: Tape into box & H4: Remote control onto box \\
\bottomrule
\end{tabular}}
\end{table}

\textbf{Bank quality.} The H1 adapter did not successfully complete its own task after training with 75 demonstrations, whereas H2--H4 did. We retain H1 in the bank, but it is absent from every route's Top-2 support and therefore contributes no residual to the evaluated target policy.
\FloatBarrier

\section{Historical Adapter Characterization}
\label{sec:E}

Before historical reuse, we test whether adapters develop stable and distinguishable internal responses in the shared structured adaptation space. We characterize $G_v$ in the video route through its layerwise and headwise responses. We use these responses as adapter signatures for analysis, while target-loss $q$ remains the candidate-selection criterion.

\subsection{\texorpdfstring{Adapter-Specific $G_v$ Signatures}{Adapter-Specific Gv Signatures}}
\label{sec:E.1}

We pass identical common-panel samples through frozen historical adapters H1--H15. FastWAM's 30 layers and 24 heads per layer produce one layer-head $G_v$ pattern per observation and adapter.

\begin{figure}[!t]
\centering
\includegraphics[width=\linewidth,height=.73\textheight,keepaspectratio]{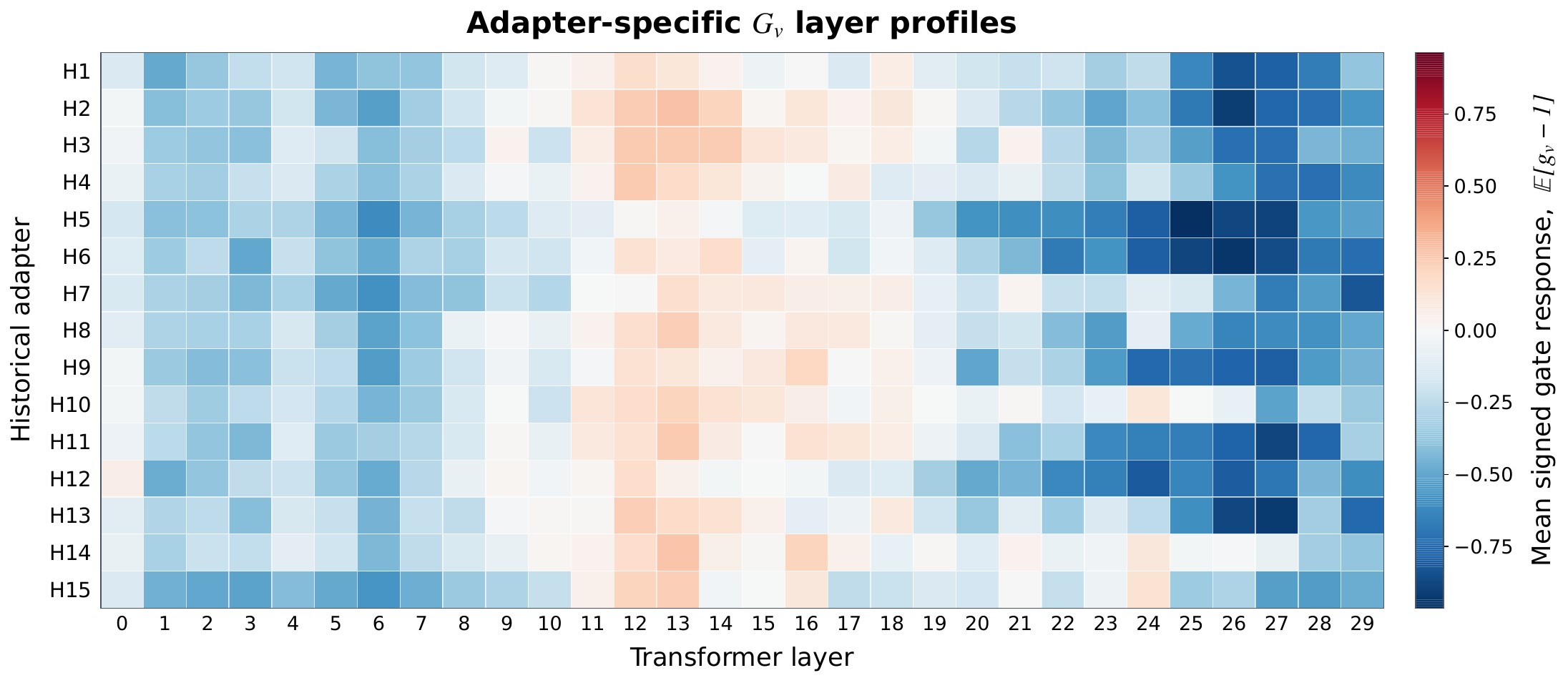}
\caption{\textbf{Layerwise $G_v$ responses of historical adapters.} Rows are H1--H15 and columns are 30 Transformer layers. Color gives the common-panel mean signed response, $\mathbb{E}[g_v-1]$. Adapters share middle-layer enhancement and later-layer suppression while retaining distinct cross-layer patterns. The plot shows raw responses. Separability experiments remove overall level and scale.}
\label{fig:E.1}
\end{figure}

\textbf{Historical adapters share a broad depth profile while retaining adapter-specific cross-layer structure.} Figure~\ref{fig:E.1} shows mostly negative early-layer responses, relative enhancement through the middle layers, and stronger suppression near the final layers. Their locations and magnitudes vary across H1--H15, so a global gate magnitude cannot capture these signatures. We therefore remove overall level and scale from layer-shape features for the cross-task analysis below, while retaining layerwise statistics and full headwise features as complementary views.

\subsection{Cross-Task Separability}
\label{sec:E.2}

The separability study uses 15 adapters and 360 common-panel windows, giving 5,400 adapter--observation instances. We first split observations by episode. We then remove one complete observation task from training to test whether signatures remain identifiable across tasks.

\begin{figure}[t!]
\centering
\includegraphics[width=\linewidth,height=.73\textheight,keepaspectratio]{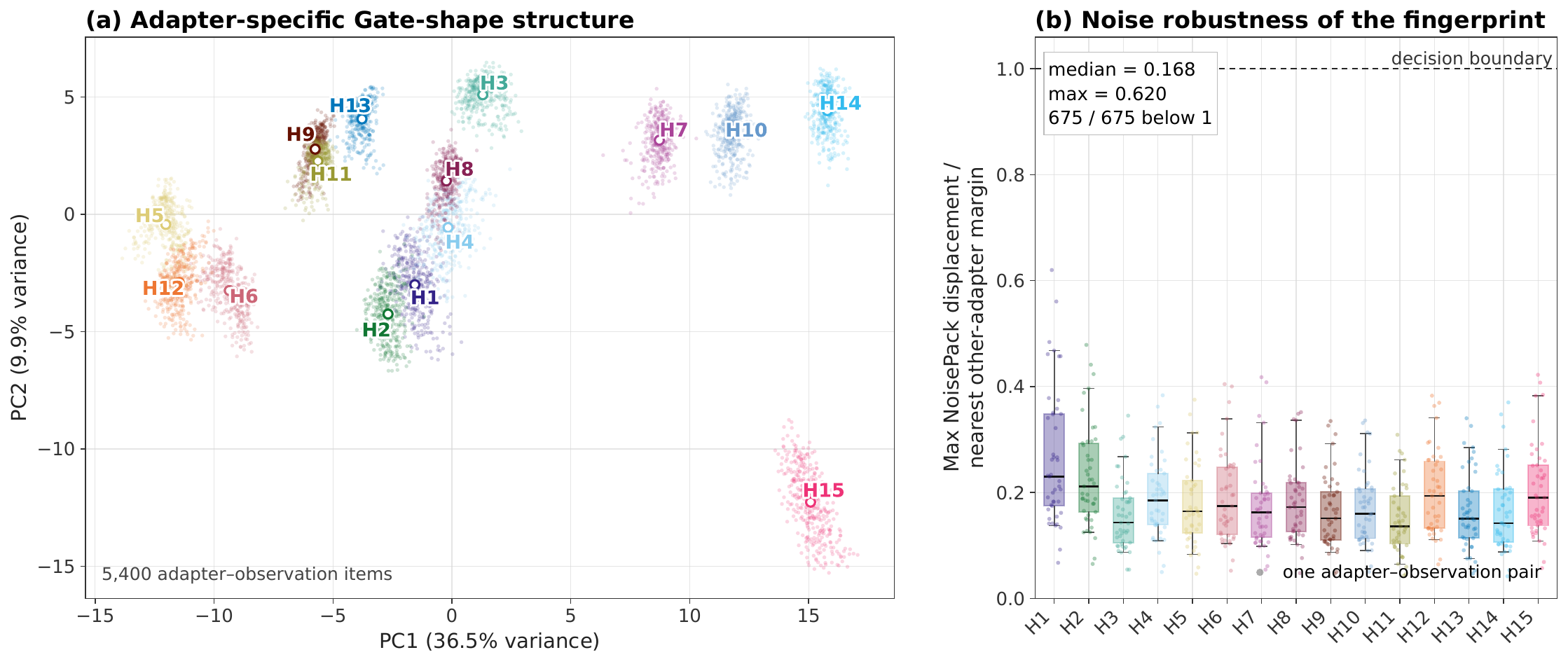}
\caption{\textbf{Separability and noise stability of historical $G_v$ signatures.} {(a)} PCA projections of layer-shape features from 5,400 adapter--observation instances separate H1--H15. {(b)} The ratio $\rho$ compares maximum NoisePack displacement with the nearest-other-adapter separation margin. All 675 groups remain below $\rho=1$. Table~\ref{tab:E.1} and Section~\ref{sec:E.3} give the quantitative evaluation.}
\label{fig:E.2}
\end{figure}

{ARI (Adjusted Rand Index)} and {NMI (Normalized Mutual Information)} measure agreement between unsupervised clusters and adapter identities, with 1 indicating exact agreement. The {Silhouette score} increases with within-cluster compactness and between-cluster separation.

\textbf{Cross-layer structure identifies historical adapters across observation tasks.} A global scalar gate magnitude gives Top-1 accuracies of 0.669 and 0.661 under episode-held-out and task-held-out evaluation. Layer-shape features reach 1.000 in both settings and remain at 1.000 when one NoisePack and one task are jointly held out. Without adapter labels, K-means also obtains ARI=NMI=1.000, so its 15 clusters correspond exactly to H1--H15. The permutation test confirms that this separation exceeds random-label results. Historical-adapter differences are therefore encoded primarily in the cross-layer structure of $G_v$ rather than its mean gate magnitude.

\subsection{Robustness to Noise Perturbations}
\label{sec:E.3}

We next test signature stability under input noise. Repeating 45 base observations for 15 fixed adapters under 4 independent NoisePacks yields 2,700 samples.

For adapter $a$ and observation $o$, define
\begin{equation}
\rho_{a,o} = \frac{ \max_n \left\| z_{a,o,n}-\bar z_{a,o} \right\|_2 }{ \min_{b\neq a} \left\| \bar z_{a,o}-\bar z_{b,o} \right\|_2 },
\end{equation}
The numerator is the largest noise-induced displacement for one adapter--observation pair, and the denominator is its distance to the nearest other adapter signature. A value $\rho<1$ means that even the worst perturbation remains within the nearest-other-adapter separation margin.

\textbf{Noise-induced variation remains smaller than the separation between adapters.} We obtain $\operatorname{median}(\rho)=0.1679$ and $\max(\rho)=0.6200$, with all 675 adapter--observation groups satisfying $\rho<1$. Across NoisePacks, same-adapter layer-shape cosine similarity has median 0.9976 and minimum 0.9397. Shape ICC for repeated measurements has median 0.9841. The historical adapters therefore form stable and distinguishable route-level residual signatures that persist across observation tasks and noise. This evidence supports organizing historical adaptation by functional route, while target-loss $q$ rather than these signatures selects candidates.

\begin{table}[!t]
\caption{\textbf{Separability and noise stability of historical $G_v$ signatures.} We compare global scalar magnitude with layer-shape features using classification, clustering, and stability metrics. Task+Noise denotes leave-one-noise-pack-and-task-out evaluation. Top-1 is a fraction. Section~\ref{sec:E.3} defines the noise settings, and dashes mark unreported metrics.}
\label{tab:E.1}
\centering
\normalsize
\setlength{\tabcolsep}{7pt}
\renewcommand{\arraystretch}{1.18}
\begin{tabular}{@{}lcl@{}}
\toprule
\textbf{Evaluation} & \textbf{Scalar} & \textbf{Layer-shape} \\
\midrule
Episode-held-out Top-1 & 0.669 & 1.000 \\
Leave-one-task-out Top-1 & 0.661 & 1.000 \\
K-means clustering & --- & ARI 1.000, NMI 1.000, Silhouette 0.646 \\
Permutation test & --- & Observed 1.000, $p=0.004975$ \\
Task+Noise held-out Top-1 & 0.644 & 1.000 \\
Paired shape cosine & --- & Median 0.9976, Min 0.9397 \\
Shape ICC & --- & Median 0.9841 \\
\bottomrule
\end{tabular}

\end{table}

\section{Experience Persistence and Bank Expansion}
\label{sec:F}

This appendix supports Section~\ref{sec:6}. Sections~\ref{sec:F.1}--\ref{sec:F.2} distinguish exact single-task folding from group-level shared approximation. Section~\ref{sec:F.3} reports empirical folding and consolidation results. Section~\ref{sec:F.4} gives the bank expansion protocol after experience accumulates. Section~\ref{sec:F.5} analyzes composition consistency across six target groups.

\subsection{Exact Folding of a Fixed Routed Composition}
\label{sec:F.1}

\paragraph{Parallel residual composition.}

We first consider one task or any fixed coefficient set. Folding reparameterizes its routed function as a standalone residual adapter independent of the original bank. Section~\ref{sec:F.2} separately treats compression from multiple task-specific states into one shared entry.

For route $m\in\{V,C,A\}$, consider an injection point with shared input $h$ and historical adapter IDs $S_m=\{i_1,\ldots,i_K\}$. Write the historical and new residuals uniformly as
\begin{equation}
c_j=\bar\alpha_{i_j,m},\quad
d_j(\cdot)=d_{i_j,m}^{\mathrm{hist}}(\cdot)\quad(j\le K),
\qquad
c_{K+1}=\bar\eta,\quad
d_{K+1}(\cdot)=d_m^{\mathrm{new}}(\cdot;\phi_m^*).
\end{equation}
The correction to represent is
\begin{equation}
r_m(h)=\sum_{j=1}^{K+1}c_jd_j(h).
\end{equation}
We fix $c_j$ and require residuals at the same injection point to read a common input and sum in parallel. The input $h$ contains all tensors required at that point and may reflect upstream adaptation; it need not come from an anchor-only forward pass. Applying the construction at every interface yields $d_{N+1}^{m}$; the network-equivalence argument below establishes equivalence. For task-wise folding, use $c_j=\alpha_{t,i_j,m}^*$ and $c_{K+1}=\eta_t^*$ instead.

\paragraph{Linear residual $B_v$.}

Let $u=\operatorname{LN}(H_v)$ and $d_j(H_v)=W_{\beta,j}u$. Then
\begin{equation}
\sum_j c_jd_j(H_v)=\left(\sum_jc_jW_{\beta,j}\right)u
=\bar W_\beta\operatorname{LN}(H_v),\qquad
\bar W_\beta=\sum_jc_jW_{\beta,j}.
\end{equation}
Input and output dimensions are unchanged. With low-rank storage, factors can be concatenated up to the sum of their ranks. Recovering the original rank generally requires approximation. Candidate-specific LayerNorm affine parameters and projection biases should first be absorbed into effective matrices and biases, with the latter combined as $\bar b_\beta=\sum_jc_jb_{\beta,j}$.

\paragraph{Bottleneck residuals.}

Let $u=\operatorname{LN}(H)$. For each candidate, write
\begin{equation}
d_j(H)=U_j\operatorname{SiLU}(D_j u),\qquad
D_j\in\mathbb R^{r_j\times D},\quad U_j\in\mathbb R^{D\times r_j}.
\end{equation}
Construct
\begin{equation}
\bar D=\begin{bmatrix}D_1\\D_2\\\vdots\\D_{K+1}\end{bmatrix},\qquad
\bar U=\begin{bmatrix}c_1U_1&c_2U_2&\cdots&c_{K+1}U_{K+1}\end{bmatrix}.
\end{equation}
Since SiLU acts elementwise,
\begin{equation}
\bar U\operatorname{SiLU}(\bar D u)
=\sum_{j=1}^{K+1}c_jU_j\operatorname{SiLU}(D_j u)
=r_m(H).
\end{equation}
The folded width is $R=\sum_jr_j$, or $(K+1)r$ for equal widths; lossless representation at the original width is generally impossible. This construction requires the same elementwise activation, no stochastic dropout, and normalization reducible to a common input. Absorb LayerNorm affine parameters and down biases into input projections, and output scales into output projections and their biases. Stack down biases and sum up biases with the corresponding weights. Additional nonlinear or temporal operators that cannot be absorbed must remain as separate parallel residual paths.

\paragraph{Identity-centered gates.}

Following Appendix~\ref{sec:B}, $G_v$ uses $(x,V,\ell_j)=(X_v,V_v,\ell_{v,j})$, while $G_c$ uses $(V_{\mathrm{ctx}}^b,V_{\mathrm{ctx}}^b,\ell_{c,j}^b)$ for video/action branch $b\in\{v,a\}$. Each $\ell_j$ includes the full normalization, trunk, and projection. The residual relative to identity is
\begin{equation}
d_j(x,V)
=\left[2\sigma\!\left(\ell_j(x)\right)-1\right]\odot V
=\tanh\!\left(\frac{\ell_j(x)}{2}\right)\odot V.
\end{equation}
Their weighted sum is exactly
\begin{equation}
\begin{aligned}
r_m(x,V)&=\left[\sum_jc_j\tanh\!\left(\frac{\ell_j(x)}{2}\right)\right]\odot V,
\\
\bar g(x)&=1+\sum_jc_j\tanh\!\left(\frac{\ell_j(x)}{2}\right),
\qquad \widetilde V=\bar g(x)\odot V.
\end{aligned}
\end{equation}
Copying all coefficients and parameters $(c_j,\ell_j)$ into the new entry yields a multi-generator gate independent of the old bank files. Each residual path preserves its broadcasting, attention mask, and scope. This exact representation generally cannot be compressed back to a single generator of the original structure, and gate values are no longer restricted to $(0,2)$.

\paragraph{Single-projection approximation.}

Single-projection compression is an optional approximation. For linear logits $u_j=W_jx+b_j$, if all $u_j$ and $\bar u=\sum_jc_ju_j$ are sufficiently small, $\tanh(u/2)=u/2+O(u^3)$ gives
\begin{equation}
\bar g(x)\approx 1+\frac12\sum_jc_j(W_jx+b_j)
\approx 2\sigma(\bar W x+\bar b),\qquad
\bar W=\sum_jc_jW_j,\quad \bar b=\sum_jc_jb_j,
\end{equation}
Set $b_j=0$ when there is no bias. The componentwise error is $O(\sum_j|c_j||u_j|^3+|\bar u|^3)$, so both individual and combined logit magnitudes must be checked. This argument does not yield a structurally identical single-projection representation when nonlinear trunks are present. Using the approximation requires validating output error and closed-loop performance.

\paragraph{Proposition (network equivalence for fixed coefficients).}
For fixed task-specific or shared coefficients, replacing every injection point exactly with the constructions above preserves the full network output when all other computation, module ordering, and external inputs remain unchanged.

\paragraph{Proof.}
Let $\mathcal T_p$ and $\widetilde{\mathcal T}_p$, $p=1,\ldots,P$, be state updates of the original and folded networks in topological order. State $\mathbf x_p$ contains all tensors needed subsequently. Base operators are unchanged, and each injection point satisfies a functional identity, so
\begin{equation}
\widetilde{\mathcal T}_p(\mathbf x)=\mathcal T_p(\mathbf x).
\end{equation}
Starting from identical states $\widetilde{\mathbf x}_0=\mathbf x_0$, induction gives
\begin{equation}
\widetilde{\mathbf x}_p
=\widetilde{\mathcal T}_p(\widetilde{\mathbf x}_{p-1})
=\mathcal T_p(\mathbf x_{p-1})
=\mathbf x_p.
\end{equation}
All intermediate states and final outputs therefore agree, including the effects of upstream adaptation on later interfaces. \hfill$\square$

The result holds in evaluation mode and exact arithmetic. Multi-step sampling also requires identical noise, conditioning, and sampling procedures. Export must preserve masks, caches, and other updated shared parameters, such as input encoders, and floating-point error must be checked. This equivalence applies to a routed composition with fixed coefficients. Restricting folded widths or gate generators may introduce additional structural compression error. Section~\ref{sec:F.2} treats the separate group-level approximation for compressing multiple task-specific routed states.

\subsection{From Task-Specific Routed States to a Shared Folding Entry}
\label{sec:F.2}

For a single task, Section~\ref{sec:F.1} directly provides equivalent folding under its learned coefficients. To {immediately} persist an entire target group as one standalone bank entry without retraining a full group-level adapter, multiple task-specific routed states must first be converted to shared coefficients:
\begin{equation}
\{\alpha_{t,i,m}^*,\eta_t^*\}_{t=1}^{M}
\longrightarrow \{\bar\alpha_{i,m},\bar\eta\}.
\end{equation}
GSC operates on the shared set $S_m$. TSC replaces it with $U_m=\bigcup_tS_{t,m}$, aligning by adapter ID and zero-filling unselected coefficients. The following methods construct only the group-shared coefficients; exact folding from Section~\ref{sec:F.1} is applied afterward.

\textbf{Simple averaging (F-mean).} Take the task mean of effective coefficients and exposure:
\begin{equation}
\bar\alpha_{i,m}=\frac1M\sum_{t=1}^{M}\alpha_{t,i,m}^*,\qquad
\bar\eta=\frac1M\sum_{t=1}^{M}\eta_t^*.
\end{equation}
Average $\alpha$ directly rather than averaging $\gamma$ and $w$ separately. Because $\bar\alpha_{i,m}\ge0$ and $\sum_i\bar\alpha_{i,m}=M^{-1}\sum_t\gamma_{t,m}^*\in(0,2)$, this preserves the coefficient constraints in Section~\ref{sec:4.2.2}. It matches the mean residual at a fixed local input but not the task-averaged policy output.

At the same local input $h_{t,m}$, sharing introduces the residual difference
\begin{equation}
e_{t,m}(h_{t,m})
=\sum_{i\in S_m}(\alpha_{t,i,m}^*-\bar\alpha_{i,m})
d_{i,m}^{\mathrm{hist}}(h_{t,m})
+(\eta_t^*-\bar\eta)
d_m^{\mathrm{new}}(h_{t,m};\phi_m^*).
\end{equation}

The error in Section~\ref{sec:F.2} thus comes from sharing task-specific composition degrees of freedom, not from folding parallel residuals with fixed coefficients in Section~\ref{sec:F.1}. More consistent compositions make a shared folding entry more likely to preserve the current routed experience. If compositions differ substantially, retain the routed state until more related group-level experience is available.

\subsection{Empirical Validation of Folding and Consolidation}
\label{sec:F.3}

\textbf{Task-wise exact folding.} Following Section~\ref{sec:F.1}, we fold the fixed task-specific composition for the Long-B task of turning on the stove and placing the moka pot on it, then reload the adapter independently of the historical bank. With matched observations and action-sampling noise, FP32 folding gives a relative action $L_2$ error of $0.0000382\%$. All three paired closed-loop trials have matching success/failure outcomes (two successes each), although their trajectories are not identical. These limited numerical checks support the fixed-coefficient construction without establishing success-rate equivalence across the task distribution.

\textbf{Group-level consolidation.} Table~\ref{tab:folding-results} compares task-specific routing, F-mean (Section~\ref{sec:F.2}), and F-mean followed by folding on Long-B and Object using the same trained checkpoint within each group and matched closed-loop conditions. These diagnostics are separate from the main multi-seed benchmark. Object uses three fixed initial states per task, totaling 30 paired trials per condition with matched action-sampling noise. Inference measurements use BF16, batch size 1, and 10 sampling steps on NVIDIA L20X GPUs. We report mean time per inference call and peak PyTorch allocated memory. Timing reflects shared-device load rather than an exclusive-device benchmark.

Sharing coefficients through F-mean reduces success by 43.3 pp in both groups, while subsequent folding preserves their aggregate success rates. Thus, the observed aggregate loss arises when replacing task-specific compositions with shared coefficients. Folding reduces mean inference time by 47.3\% on Long-B and 46.7\% on Object, and peak allocated memory by 14.8\% in both groups, relative to task-specific routing. Equal aggregate success does not imply identical closed-loop behavior: on Object in BF16, one trial changes from success to failure and another from failure to success after folding. These results support validating shared coefficients before consolidation, with numerical effects assessed separately from the sharing approximation.

\begingroup
\setlength{\intextsep}{7pt plus 2pt minus 2pt}
\begin{table}[H]
\centering
\setlength{\abovecaptionskip}{4pt}
\caption{\textbf{Group-level consolidation and subsequent folding.} Time denotes mean inference time, and memory denotes peak PyTorch allocation.}
\label{tab:folding-results}
{\small
\setlength{\tabcolsep}{5pt}
\begin{tabular}{@{}llrrr@{}}
\toprule
Group & Method & Success (\%) & Time (s) & Memory (GiB) \\
\midrule
Long-B & Task-specific routing & \textbf{50.0} & 3.680 & 16.20 \\
& F-mean & 6.7 & 3.543 & 16.20 \\
& F-mean + folding & 6.7 & \textbf{1.939} & \textbf{13.80} \\
\midrule
Object & Task-specific routing & \textbf{80.0} & 3.596 & 16.20 \\
& F-mean & 36.7 & 3.595 & 16.20 \\
& F-mean + folding & 36.7 & \textbf{1.917} & \textbf{13.80} \\
\bottomrule
\end{tabular}}
\end{table}
\endgroup
\FloatBarrier

\subsection{Group-Level Bank Expansion Protocol}
\label{sec:F.4}

Long-term bank expansion follows the function-structured group adaptation in Section~\ref{sec:3}. Once related tasks and demonstrations exhibit shared operational requirements, we reorganize them as $\mathcal G_{N+1}$ and train $H_{N+1}=\{d_{N+1}^V,d_{N+1}^C,d_{N+1}^A\}$ from the common anchor $f_{\theta_0}$. The backbone remains frozen and training uses the historical-adapter action objective. The resulting $H_{N+1}$ is frozen and added to the bank as $\mathcal B\leftarrow\mathcal B\cup\{H_{N+1}\}$.

Bank expansion thus has two paths at different timescales. For immediate persistence, Sections~\ref{sec:F.1}--\ref{sec:F.2} reparameterize the current routed state into a standalone bank entry through folding. Otherwise, related experience can continue to accumulate before training a standard group-level adapter. Since subsequent candidate selection recomputes route-wise transferability from target demonstrations, neither type of new entry requires updating a cross-task neural router.

\subsection{Composition Consistency Across Target Groups}
\label{sec:F.5}

Figure~\ref{fig:F.1} complements Section~\ref{sec:5.3} with task-specific GSC Top-4 coefficients $\alpha=\gamma w$ for three routes and four candidates per route in all six groups.

\begingroup
\setlength{\intextsep}{7pt plus 2pt minus 2pt}
\begin{figure}[H]
\centering
\includegraphics[width=\linewidth,height=.73\textheight,keepaspectratio]{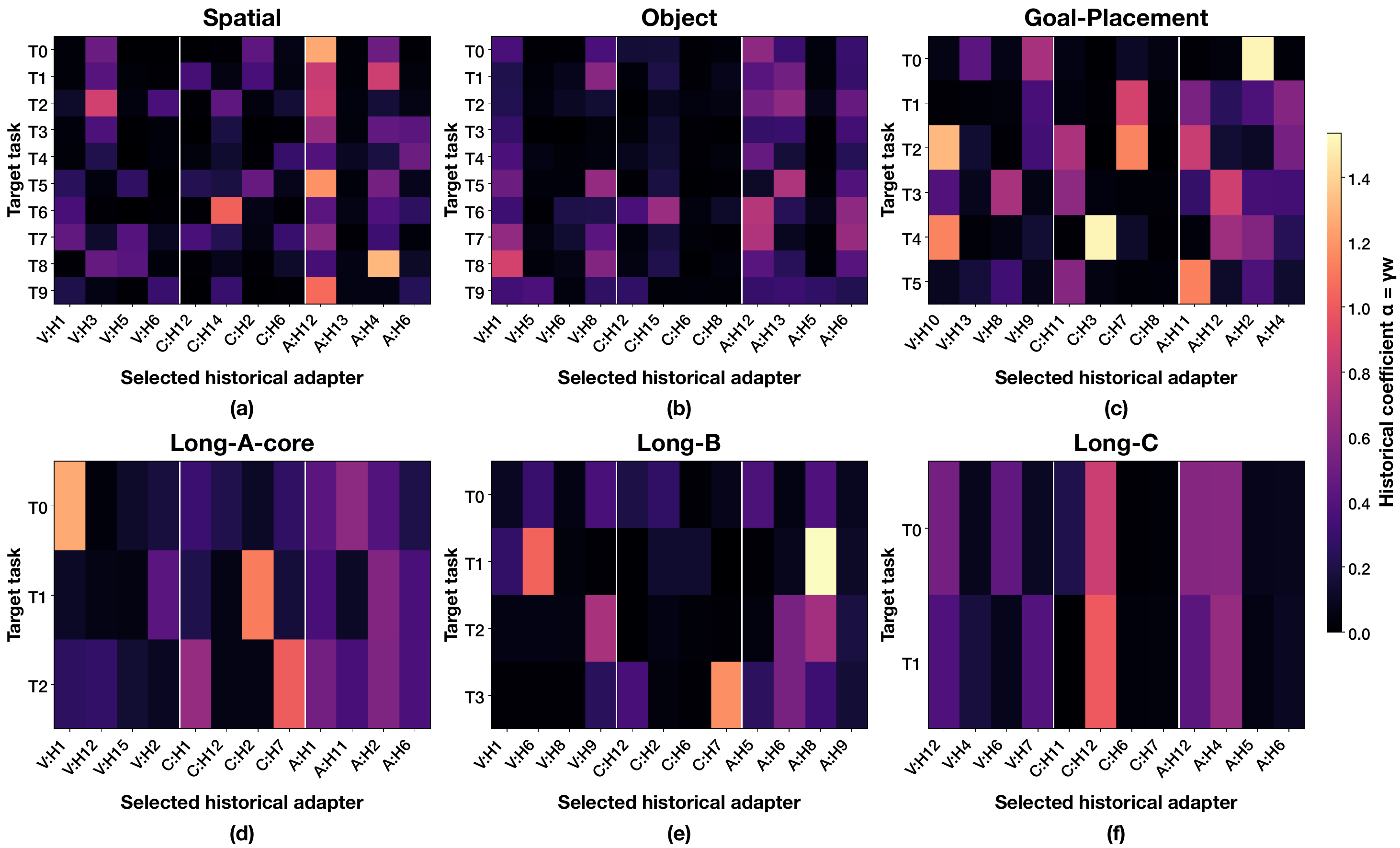}
\caption{\textbf{Task-specific Top-4 historical compositions for all six target groups.} Panels cover Spatial, Object, Goal-Placement, Long-A-core, Long-B, and Long-C. Rows denote tasks, and columns denote selected adapters grouped by video, context, and action routes. Color shows $\alpha=\gamma w$ on a shared scale. Candidate identities vary by group, so columns are not aligned across panels.}
\label{fig:F.1}
\vspace{-0.5em}
\end{figure}
\endgroup

We compute the mean task-pair distance after aligning each task's effective coefficients to 45 full-bank coordinates, $V/C/A\times H1\text{--}H15$, with zeros for inactive adapters.

Let $a_t\in\mathbb R^{45}$ be the aligned coefficient vector for task $t$, and $M$ the number of tasks in the group. The L2 distance between two distinct tasks is
\begin{equation}
D_{ts}=\lVert a_t-a_s\rVert_2.
\end{equation}
Averaging over all $\binom{M}{2}$ distinct task pairs yields the main-text metric:
\begin{equation}
\overline D=\frac{2}{M(M-1)}\sum_{1\le t<s\le M}D_{ts}.
\end{equation}
A smaller $\overline D$ indicates more similar effective composition coefficients within the group.

\FloatBarrier

\end{document}